\documentclass[11pt]{article}
\usepackage{arxiv}
\usepackage{amsmath,amssymb,mathtools,amsthm}
\usepackage{booktabs,array,graphicx,multirow,subcaption}
\usepackage{placeins}
\usepackage{algorithm,algorithmic}
\usepackage[numbers,sort&compress]{natbib}

\renewcommand{\cite}[1]{\citep{#1}}
\newcommand{\BibStyle}{unsrtnat}
\newcommand{\emptycell}{\textemdash}

\theoremstyle{plain}

\theoremstyle{definition}
\newtheorem{definition}{Definition}

\shorttitle{HyperLean: Beyond Isolated Proofs via Proof Hypergraphs}
\title{HyperLean: Beyond Isolated Proofs via Multi-Corpus Proof Hypergraphs}
\author{
  \textbf{Lin Yao}\\[3pt]
  School of Computer Science, Shanghai Jiao Tong University, Shanghai, China\\
  Zhongguancun Academy, Beijing, China\\[2pt]
  \texttt{lin.yao@sjtu.edu.cn}
}

\begin{document}

\maketitle

\begin{abstract}
Proving research-level theorems in Lean~4 requires locating and composing paper-local lemmas across large multi-file repositories, yet existing corpora are unorganized and single-shot proof generation struggles once multi-step proofs branch into new intermediate subgoals.
We introduce \textbf{HyperLean}, a unified Lean~4 proof-dependency hypergraph spanning 72 builds (17.24M declarations), with paper-disjoint splits and two 1,000-theorem, 10-domain verified benchmarks.
At training time, mixing plain Lean~4 files with offline graph-search trajectories teaches a single open-weight model (\texttt{Qwen3.5-9B}) to prove both standalone and with autonomous lookup, raising its 8-attempt pass rate from 10.8\% to 20.1\% without oracle premises.
At test time on frontier reasoning models, \textbf{subgoal-guided retrieval}---which executes partial proofs in Lean~4 and retrieves lemmas against each live subgoal from a 3.00M-declaration statement index, upstream import graph, and imported library---lifts \texttt{Kimi~K3.1} single-attempt \texttt{pass@1} from 74.5\% bare (86.0\% \texttt{pass@4}) to \textbf{97.3\%} (Easy 99.4\%, Medium 98.6\%, Hard \textbf{93.3\%}), outperforming interactive Lean feedback alone (93.8\%, Hard 84.2\%; McNemar $p = 3.6 \times 10^{-7}$ overall, $p = 1.4 \times 10^{-5}$ Hard) with fewer mean turns (3.11 vs.\ 3.24) and 31.1\% fewer Lean subgoal probes.
\end{abstract}

\section{Introduction}
\label{sec:intro}

Interactive theorem provers such as Lean~4~\cite{demoura2021lean4} and Mathlib~\cite{mathlib2020} guarantee machine-checked mathematical correctness by construction.
Recent neural provers~\cite{yang2023leandojo,xin2024deepseekprover15,lin2025goedelprover,ren2025deepseekproverv2,wang2025kiminaprover} have made rapid progress on competition benchmarks such as miniF2F~\cite{zheng2022minif2f} and PutnamBench~\cite{tsoukalas2024putnambench}.
Research-paper formalizations, however, present a qualitatively different bottleneck: proving a theorem inside a formal paper requires discovering and composing paper-local definitions, intermediate lemmas, and cross-module dependencies across large multi-file repositories.

Two obstacles currently limit retrieval-augmented theorem proving at this scale.
First, at the \emph{data and training level}, raw Lean repositories mix unfinished proofs (\texttt{sorry} or custom axioms) with clean theorems and lack paper-disjoint evaluation splits; meanwhile, standard whole-proof training flattens files into isolated documents, so models either ignore retrieved premises at test time or rely on unrealistic oracle premise lists.
Second, at the \emph{test-time reasoning level}, multi-step research proofs quickly reduce an initial goal $g_0$ into new intermediate subgoals $g_k$ whose variables and structure differ from the original statement; querying only top-level text misses these live subgoals, whereas pure compiler trial-and-error wastes Lean execution rounds guessing library and helper names.

We address both gaps in \textbf{HyperLean} (Figure~\ref{fig:framework}) by building a single unified proof-dependency hypergraph and using it across both training and test-time reasoning through three contributions:
\begin{figure}[t]
\centering
\includegraphics[width=\linewidth]{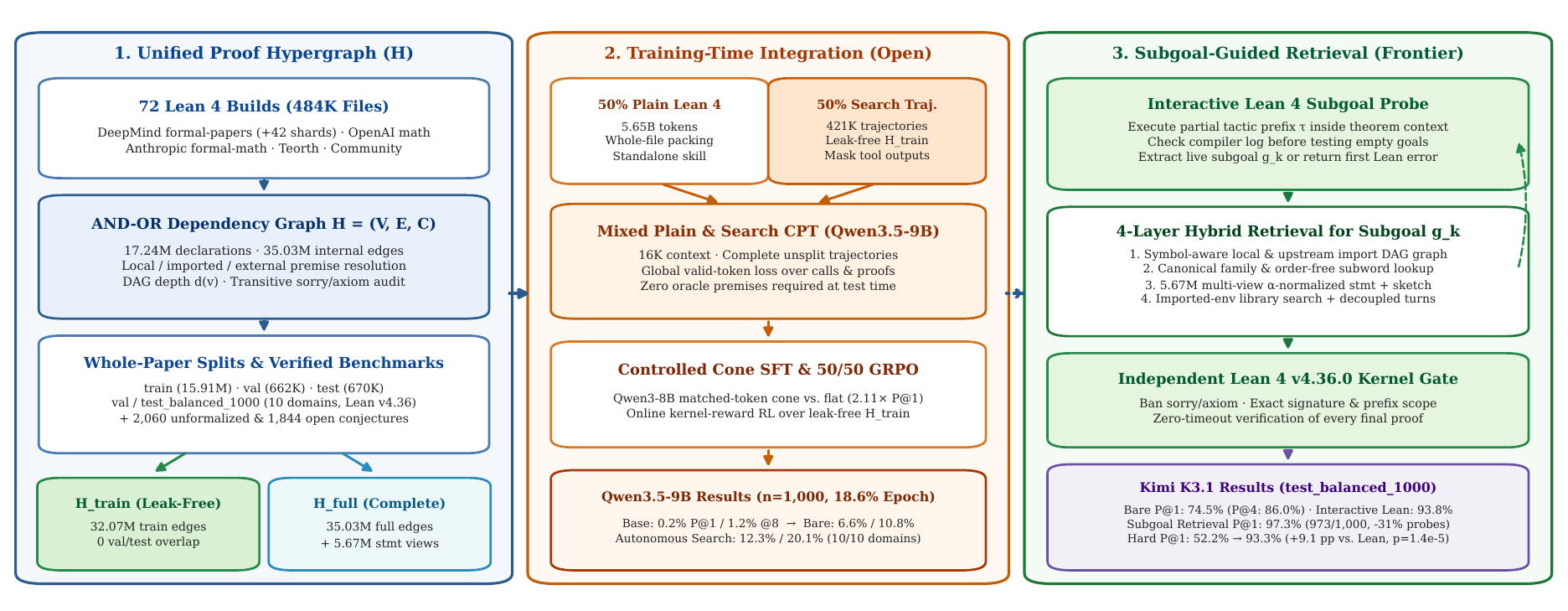}
\caption{\textbf{Overview of the HyperLean Framework.} Stage~1 builds a 72-build proof hypergraph with whole-paper splits and 1,000-item benchmarks; Stage~2 trains open-weight provers via mixed plain-and-search CPT; Stage~3 performs test-time autonomous and subgoal-guided retrieval under Lean~4 kernel verification.}
\label{fig:framework}
\end{figure}
\begin{enumerate}
    \item \textbf{Unified Proof Hypergraph and Stratified Benchmarks.}
    We unify 72 Lean~4 builds (Google DeepMind \texttt{formal-papers}~\cite{formalpapers2026} plus 42 arXiv shards, \texttt{openai/math}~\cite{openaimath2026}, \texttt{anthropics/formal-math}~\cite{anthropicformalmath2026}, Teorth, and community repositories) into a provenance-locked index of 17.24M declarations and 164.3M proof-premise records (35.03M internal declaration-to-declaration edges).
    We release a strictly leak-free training graph ($\mathcal{H}_{\text{train}}$), a complete graph ($\mathcal{H}_{\text{full}}$), and two 10-domain kernel-verified 1,000-theorem benchmarks at \url{https://github.com/synsis/CanonLeanBridge}.
    \item \textbf{Training-Time Graph Integration for Open-Weight Provers.}
    Rather than assuming oracle premise lists at test time, we mix plain Lean~4 files with offline, zero-leakage hypergraph-search trajectories (masking retrieved tool outputs from the cross-entropy loss) during continual pretraining.
    After 18.6\% of one epoch on \texttt{Qwen3.5-9B} (without SFT or RL), one frozen checkpoint lifts our 1,000-theorem benchmark from 0.2\% base \texttt{pass@1} to 6.6\% bare (10.8\% at 8 attempts) and 12.3\% with autonomous graph search (20.1\% at 8 attempts), winning across all 10 mathematical domains.
    Controlled 10.20M-token SFT and online GRPO ablations on \texttt{Qwen3-8B} further verify the causal effect of dependency-cone composition.
    \item \textbf{Test-Time Subgoal-Guided Retrieval for Frontier Provers.}
    We introduce a training-free subgoal-guided retrieval loop that executes partial tactic prefixes in Lean~4, inspects each live intermediate subgoal, and combines a 3.00M-declaration name-independent statement index (extended to 5.67M multi-view keys in our public release), symbol-aware local and upstream-import graph ranking, and environment-scoped library search under decoupled retrieval turns.
    On our 1,000-theorem benchmark, this raises \texttt{Kimi~K3.1} single-attempt \texttt{pass@1} from 74.5\% bare to \textbf{97.3\%} (Easy 99.4\%, Medium 98.6\%, Hard \textbf{93.3\%}), surpassing 4-attempt bare proving (86.0\%) and decisively outperforming interactive Lean without retrieval (93.8\%, Hard 84.2\%; McNemar $p = 3.6 \times 10^{-7}$ overall, $p = 1.4 \times 10^{-5}$ Hard) while using fewer mean turns (3.11 vs.\ 3.24) and cutting Lean probe calls by 31.1\%.
\end{enumerate}

\section{Related Work}
\label{sec:related}

\paragraph{Neural Theorem Proving and Research-Project Contexts.}
LeanDojo and ReProver~\cite{yang2023leandojo} extracted tactic states and premise links from Mathlib for retrieval-augmented proving.
Subsequent provers, including Lean-STaR~\cite{lin2024leanstar}, DeepSeek-Prover-V1.5/V2~\cite{xin2024deepseekprover15,ren2025deepseekproverv2}, Goedel-Prover/V2~\cite{lin2025goedelprover,lin2025goedelproverv2}, Kimina-Prover~\cite{wang2025kiminaprover}, BFS-Prover~\cite{xin2025bfsprover}, and Seed-Prover~\cite{chen2025seedprover}, scaled synthetic formalization, tree search, and verifier-guided RL on miniF2F~\cite{zheng2022minif2f}, ProofNet~\cite{azerbayev2023proofnet}, and PutnamBench~\cite{tsoukalas2024putnambench}.
Beyond competition problems, miniCTX~\cite{hu2024minictx} introduced real-project contextual proving, LeanAgent~\cite{kumarappan2025leanagent} explored lifelong multi-repository proving, Formal Conjectures~\cite{formalconjectures2026} structured open and solved research statements, and build-level indices such as \texttt{lean-builds-index}~\cite{motemath2026} cataloged repository commits and trust metadata.
HyperLean builds on these foundations with a uniform 72-build, 17.24M-declaration index and frozen whole-paper splits across newly released formal-paper corpora~\cite{formalpapers2026,openaimath2026,anthropicformalmath2026}.

\paragraph{Dependency Graphs, Premise Selection, and Agentic Proving.}
Recent work leverages Lean~4 dependency graphs for premise retrieval and analysis: LeanGraphSearch~\cite{xu2026leangraphsearch} propagates relevance over Mathlib's multi-hop dependency graph, DAPS~\cite{daps2026} trains a dependency-aware premise selector over 53 Blueprint projects, TheoremGraph~\cite{kurgan2026theoremgraph} links informal arXiv theorems to 388K Lean declarations, LeanSearch~v2~\cite{leansearchv2_2026} performs iterative sketch-retrieve-reflect premise search, Lean Atlas~\cite{yanahama2026leanatlas} extracts dependency cones for human semantic auditing, and CoCo-Prover~\cite{cocoprover2026} combines proof hypergraphs with agent routing for program verification.
In parallel, OProver~\cite{oprover2026} unified retrieval, compiler feedback, and RL in an agentic Lean~4 framework.
Whereas prior systems treat dependency graphs mainly as static external retrievers or auditing layers, HyperLean uses one unified proof hypergraph both during training (mixing plain code and offline search trajectories in CPT) and at test time (coupling live Lean~4 subgoal states with name-independent statement, graph, and library retrieval).

\section{Unified Multi-Corpus Proof Hypergraph and Stratified Dataset}
\label{sec:data}

\subsection{Source-Derived AND-OR Proof Hypergraph and Provenance}

\begin{definition}[Source-Derived AND-OR Proof Hypergraph]
A collection of Lean~4 repositories forms a directed labeled AND-OR hypergraph $\mathcal{H} = (\mathcal{V}, \mathcal{E}, \mathcal{C})$, where:
(i)~each node $v \in \mathcal{V}$ is a top-level declaration (\texttt{theorem}, \texttt{lemma}, \texttt{def}, \texttt{structure}, \texttt{class}, \texttt{inductive}, \texttt{instance}, or \texttt{abbrev}) with unique integer identifier $\operatorname{id}(v)$, repository commit, source byte span $[b_{\text{start}}(v), b_{\text{end}}(v))$, sanitized declaration header $h(v)$, normalized statement hash $h_{\text{type}}(v)$, proof line count $L(v)$, proof-status tag, and topological DAG depth $d(v)$;
(ii)~each directed hyperedge $e_p = (P(e_p) \to v) \in \mathcal{E}$ (indexed by \texttt{proof\_\allowbreak id} $p$) links the joint set of source-referenced upstream premises $P(e_p)$ to the target declaration $v$ proved by $p$ across three resolution tiers (\texttt{local\_\allowbreak file}, \texttt{imported\_\allowbreak module}, and \texttt{external\_\allowbreak symbol}); and
(iii)~$\mathcal{C}$ indexes mathematical symbols occurring in each declaration's type signature.
\end{definition}

We distinguish explicitly between \emph{source-derived} hypergraph relations (extracted by static Lean~4 source parsing across heterogeneous toolchains without recompilation) and \emph{kernel-verified} correctness (enforced by the Lean~4 \texttt{v4.36.0} kernel during benchmark construction and evaluation).
In storage, each internal proof link is indexed in two dual orientations: the \emph{dependency-lookup} orientation $v \to u$ (where the \texttt{out-degree} of $v$ counts its immediate upstream premises $|P(e_p)|$, and $\operatorname{dist}(u,v)$ denotes the shortest directed reverse-BFS hop distance from $v$ to $u$) and the \emph{proof-construction} orientation $u \to v$ (where the \texttt{in-degree} of $u$ counts downstream declarations that invoke $u$).

\paragraph{Why an AND-OR Hypergraph Rather Than a Pairwise Graph.}
An ordinary directed graph with isolated edges $a \to b$ and $c \to b$ cannot distinguish whether $a$ alone proves $b$ or whether $a$ and $c$ are jointly required.
In $\mathcal{H}$, proof relations separate into three structures:
(1)~\emph{Conjunctive (AND) hyperedges:} all premises referenced under the same \texttt{proof\_\allowbreak id} form one hyperedge $\{a, c\} \to b$, so transitive \texttt{sorry}/axiom taint propagates conjunctively (if any premise in $P(e_p)$ is tainted, $e_p$ is tainted).
(2)~\emph{Disjunctive (OR) proof alternatives:} distinct hyperedges with different \texttt{proof\_\allowbreak id}s landing on the same normalized statement hash $h_{\text{type}}$ (209,791 cross-corpus clusters) record alternative candidate proofs of syntactically matching signatures (for example, \texttt{bernoulli\_\allowbreak eight\_\allowbreak eq} has 10 clean proofs across 5 builds, 6--21 lines, depths 1--3).
(3)~\emph{Biconditionals ($\leftrightarrow$) and acyclicity:} equivalences ($P \leftrightarrow Q$) appear as single declaration nodes whose \texttt{.mp} and \texttt{.mpr}/\texttt{rw} directions are invoked downstream, preserving one-way acyclicity in proof construction while supporting reverse dependency-cone lookup.

Across 72 repository builds spanning 484,156 Lean~4 files, $\mathcal{H}$ records 17,243,506 declarations (13,353,403 clean solvable theorems/lemmas plus 3,890,103 definitions, structures, instances, and open or unfinished declarations), 164,311,102 proof-premise reference records (35.03M internal declaration-to-declaration edges and 129.28M external symbol links), 178,582,129 type-concept entries, and 209,791 duplicate \texttt{type\_\allowbreak hash} clusters.

\begin{figure*}[t]
\centering
\includegraphics[width=\textwidth]{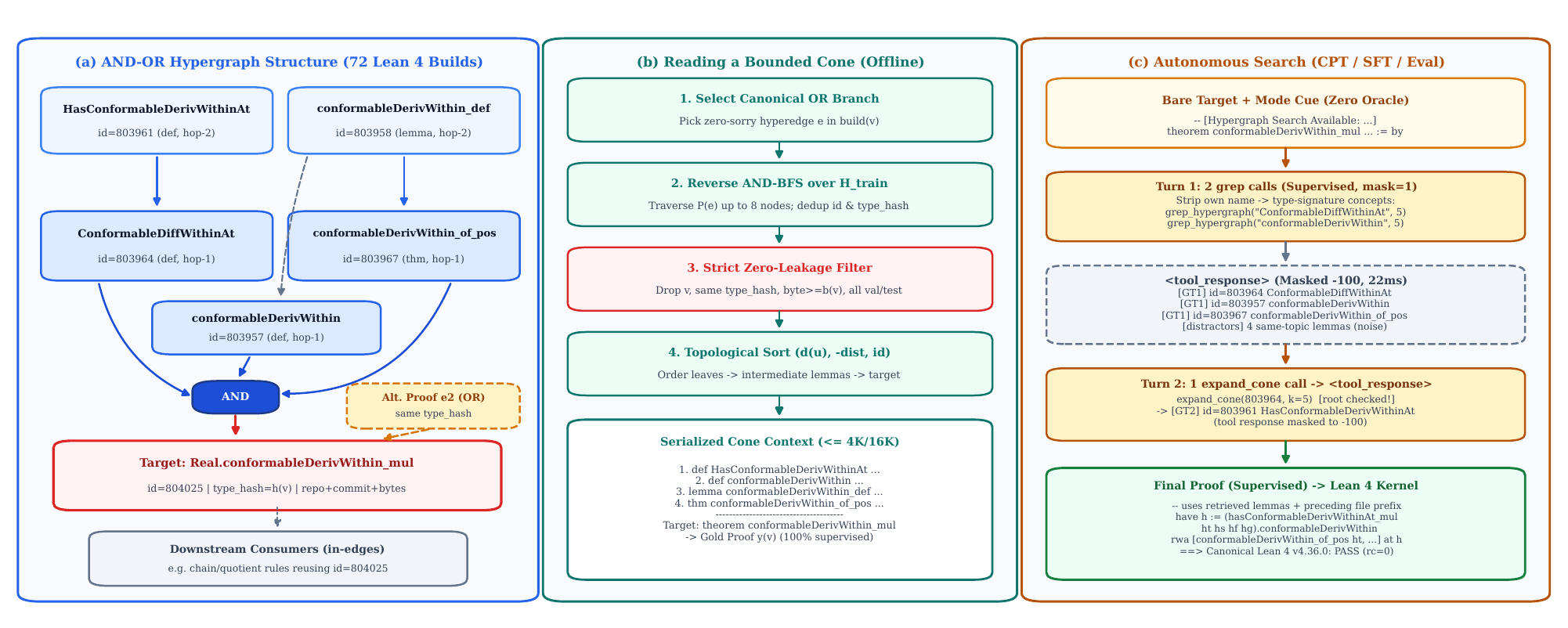}
\caption{\textbf{Worked Example of the HyperLean AND-OR Hypergraph (\texttt{Real.\allowbreak conformableDerivWithin\_\allowbreak mul}, \texttt{id=804025}).} (a)~Joint premises bundle into an AND hyperedge with OR proof alternatives. (b)~Reverse AND-BFS extracts a leak-free bounded cone. (c)~Autonomous multi-turn search queries type concepts and expands upstream premises without oracle cones.}
\label{fig:walkthrough}
\end{figure*}

\paragraph{Concrete Walkthrough: Construction, Cone Reading, and Search for a Single Theorem.}
Figure~\ref{fig:walkthrough} traces a real multi-hop theorem, \texttt{Real.\allowbreak conformableDerivWithin\_\allowbreak mul} (\texttt{id=804025}), across all three stages of HyperLean.
Let $\mathcal{H}_{\text{train}} = (\mathcal{V}_{\text{train}}, \mathcal{E}_{\text{train}}, \mathcal{C}_{\text{train}})$ denote the strictly \texttt{train}-only subgraph (Section~\ref{sec:splits}).
\begin{enumerate}
    \item \emph{Construction (Figure~\ref{fig:walkthrough}a):} Our parser scans every Lean~4 file across all 72 builds, records provenance (\texttt{repo}, \texttt{commit\_\allowbreak sha}, \texttt{rel\_\allowbreak path}, byte span $[b_{\text{start}}, b_{\text{end}})$, normalized signature hash $h_{\text{type}}(v)$), and resolves every identifier inside the proof body against preceding declarations in the same file (\texttt{local\_\allowbreak file}), exported declarations from imported modules (\texttt{imported\_\allowbreak module}), and external Mathlib/core symbols (\texttt{external\_\allowbreak symbol}). For \texttt{id=804025}, all three immediate dependencies \{\texttt{Conformable\allowbreak DiffWithinAt} (\texttt{803964}), \texttt{conformable\allowbreak DerivWithin} (\texttt{803957}), \texttt{conformable\allowbreak DerivWithin\_\allowbreak of\_\allowbreak pos} (\texttt{803967})\} share one \texttt{proof\_\allowbreak id} and enter a conjunctive \textbf{AND} gate feeding into \texttt{804025}, while their upstream premises (\texttt{HasConformable\allowbreak DerivWithinAt} \texttt{803961}, \texttt{conformable\allowbreak DerivWithin\_\allowbreak def} \texttt{803958}) sit at hop~2. Alternative proofs sharing $h_{\text{type}}$ attach as disjunctive \textbf{OR} hyperedges ($e_2$), while downstream theorems attach as consumers. Strongly connected components and longest-path lengths over all internal edges yield each declaration's topological depth $d(v)$.
    \item \emph{Reading a Bounded Cone Offline (Figure~\ref{fig:walkthrough}b):} Given any target $\operatorname{id}(v)$, a caller extracts a bounded upstream proof cone from the relational index in four deterministic steps: select the canonical zero-\texttt{sorry} OR hyperedge $e$, run reverse AND-BFS over $P(e)$ in $\mathcal{H}_{\text{train}}$ (up to 8 visited declarations, deduplicating by $\operatorname{id}$ and $h_{\text{type}}$), apply the zero-leakage filter (blocking $v$, any same-$h_{\text{type}}$ copy, any same-file declaration at $b \ge b_{\text{start}}(v)$, and all \texttt{val}/\texttt{test} nodes), and topologically sort by $(d(u), -\operatorname{dist}(u,v), \operatorname{id}(u))$ before loading the exact byte spans from disk.
    \item \emph{Autonomous Search at Training and Test Time (Figure~\ref{fig:walkthrough}c):} Without an oracle cone, the prover receives only the bare theorem header plus a one-line mode cue, strips the target's own new name to extract type-signature concepts (\texttt{Conformable\allowbreak DiffWithinAt}, \texttt{conformable\allowbreak DerivWithin}), issues two \texttt{grep\_\allowbreak hypergraph} calls in Turn~1 (recovering 1-hop premises alongside same-topic distractors in 22\,ms), follows AND hyperedges upward via \texttt{expand\_\allowbreak cone(803964)} in Turn~2 to reach hop-2 definitions (\texttt{803961}), and composes the retrieved lemmas with the target's preceding file prefix into a Lean~4 kernel-verified proof, with all \texttt{<tool\_\allowbreak response>} tokens masked to $-100$ during training.
\end{enumerate}

\begin{figure}[t]
\centering
\includegraphics[width=\linewidth]{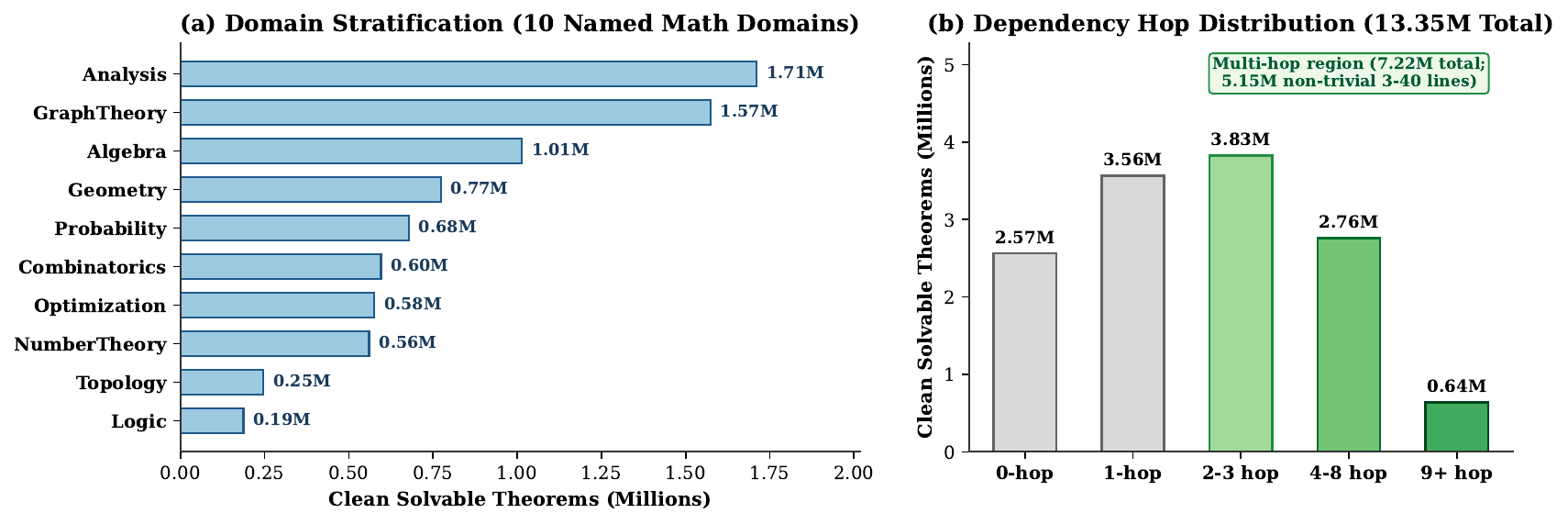}
\caption{\textbf{Stratified Census of Clean Solvable Theorems (13.35M).} (a)~Distribution across 10 named mathematical domains (excluding 5.44M numeric-ID arXiv modules). (b)~Dependency hop depth distribution, highlighting the 5.15M non-trivial multi-hop subset (3--40 proof lines).}
\label{fig:corpus}
\end{figure}

\begin{table}[t]
\centering
\caption{\textbf{Multi-Corpus Lean~4 Proof Hypergraph Census.} Clean solvable theorems and non-trivial multi-hop counts ($d(v)\ge 2$, premise out-degree $\ge 2$, 3--40 proof lines) across 27,471 paper/module keys.}
\label{tab:corpus_census}
\small
\resizebox{\textwidth}{!}{%
\begin{tabular}{lrrr}
\toprule
\textbf{Corpus Group} & \textbf{Clean Theorems} & \textbf{Multi-Hop Non-Trivial} & \textbf{Share of Multi-Hop Total} \\
\midrule
Google (\texttt{formal-papers} + 42 shards) & 10,689,024 & 4,599,659 & 89.36\% \\
OpenAI (\texttt{openai/math}) & 2,486,977 & 504,117 & 9.79\% \\
Teorth (\texttt{IEANTN}, \texttt{analysis}, \texttt{pfr}, etc.) & 64,050 & 18,188 & 0.35\% \\
Anthropic (\texttt{anthropics/formal-math}) & 80,996 & 15,172 & 0.29\% \\
Community / Hunyuan / CanonLeanBridge / Other & 32,356 & 10,185 & 0.20\% \\
\midrule
\textbf{Total (72 builds, 27,471 paper keys)} & \textbf{13,353,403} & \textbf{5,147,321} & \textbf{100.00\%} \\
\bottomrule
\end{tabular}%
}
\end{table}

\subsection{Whole-Paper Partitions, Transitive Taint Taxonomy, and Dual Hypergraphs}
\label{sec:splits}

We partition all 17,243,506 declarations by whole-paper hash into four disjoint slices (CPT, SFT, and RL operate as dynamic tag filters over \texttt{train}):
(i)~\textbf{\texttt{train}} (15,908,819 declarations, 92\% of papers);
(ii)~\textbf{\texttt{val}} (661,829 strictly clean declarations across 93 held-out \texttt{google/formal-papers} papers);
(iii)~\textbf{\texttt{test}} (670,468 strictly clean declarations across 112 held-out papers); and
(iv)~\textbf{\texttt{open\_\allowbreak conjectures}} (1,844 live-audited unsolved problems strictly separated from training and evaluation).
The remaining 546 declarations out of 17,243,506 consist of 483 tainted evaluation-paper declarations quarantined from \texttt{val}/\texttt{test} and 63 filtered conjecture records (58 stale-open Erd\H{o}s problems already resolved in \texttt{teorth/erdosproblems} plus 5 linter test fixtures), reconciling the corpus total exactly.
Table~\ref{tab:corpus_census} and Figure~\ref{fig:corpus} summarize the theorem census across corpora, 10 named mathematical domains, 5 hop buckets, and 5 proof-length tiers.

From the quarantined \texttt{val} and \texttt{test} pools, we extract two 100\% Lean~4 \texttt{v4.36.0} kernel-pre-verified, 10-domain stratified benchmarks with zero \texttt{rfl} or \texttt{sorry} proofs and zero paper overlap:
\texttt{val\_balanced\_1000} (1,000 items across 64 unseen papers, 94.8\% multi-hop, 345 easy / 347 medium / 308 hard) and \texttt{test\_balanced\_1000} (1,000 items across 63 unseen papers, 96--106 items per domain across all 10 domains, 98.0\% multi-hop, 346 easy / 356 medium / 298 hard).
We never return un-sampled declarations from held-out \texttt{val}/\texttt{test} papers into \texttt{train}, because sibling theorems in the same paper share local definitions and lemma names (adding under 4\% training volume at the cost of evaluation-paper leakage).

Using transitive taint propagation over $\mathcal{E}$ plus live cross-checking against \texttt{teorth/erdosproblems}, we assign every declaration one of five proof-status tags (full counts reconciled in Appendix Table~\ref{tab:s1_taxonomy}): \texttt{verified\_\allowbreak proof} (21,807), \texttt{clean\_\allowbreak source\_\allowbreak proof} (17,208,736), \texttt{math\_\allowbreak solved\_\allowbreak unformalized} (2,060 literature-proved theorems still marked \texttt{sorry} in Lean~4), \texttt{open\_\allowbreak conjecture\_\allowbreak unsolved} (1,844), and \texttt{partial\_\allowbreak sorry\_\allowbreak or\_\allowbreak axiom} (8,996, including 792 locally \texttt{sorry}-free proofs transitively tainted up to 7 hops upstream).
We release two open-source graphs: the strictly leak-free \textbf{training hypergraph} $\mathcal{H}_{\text{train}}$ (32,073,837 edges where both endpoints lie in \texttt{train}, zero cross-split edges) and the \textbf{complete hypergraph} $\mathcal{H}_{\text{full}}$ (35,027,709 edges across all 72 builds).

\subsection{Span Sanitization, Access Policies, and Canonical Verification}
\label{sec:verification}

Early diagnostics exposed a parser-boundary defect where raw byte spans $[b_{\text{start}}, b_{\text{end}})$ occasionally included trailing docstrings (\texttt{/-- ... -/}) or attributes (\texttt{@[simp]}) belonging to the following declaration.
We apply a nested-comment- and multiline-attribute-aware sanitizer to every extracted header and exclude trivial one-line proofs (\texttt{rfl}, \texttt{trivial}, \texttt{decide}, single-tactic \texttt{simp}/\texttt{ring}/\texttt{omega}) from multi-hop training and evaluation slices.

\paragraph{Explicit Access Policies Across Training and Evaluation.}
To prevent ambiguity, HyperLean enforces three distinct access policies:
(1)~\emph{Offline Training Graph ($\mathcal{H}_{\text{train}}$):} contains exclusively \texttt{train} declarations and edges, excluding all \texttt{val}/\texttt{test} papers and declarations.
(2)~\emph{Test-Time Autonomous and Subgoal Retrieval:} when proving a held-out theorem $v$, the tool server queries $\mathcal{H}_{\text{train}}$, the target's preceding file prefix ($b_{\text{start}} < b_{\text{start}}(v)$), and---in multi-file project evaluation---only modules explicitly transitively imported upstream of the target file in the repository's acyclic \texttt{file\_\allowbreak imports} DAG, strictly blocking $v$, any declaration sharing $h_{\text{type}}(v)$, any same-file declaration at $b \ge b_{\text{start}}(v)$, any downstream/sibling unimported files, and all other \texttt{val}/\texttt{test} papers.
(3)~\emph{Oracle-Cone Ablation:} supplies the bounded ground-truth upstream cone headers from the target's file/imports solely in our controlled \texttt{Qwen3-8B} mechanism study (Section~\ref{sec:controlled_ablation}).

\paragraph{Four-Stage Canonical Lean~4 Kernel Gate.}
All benchmark evaluation and GRPO rewards pass through four mandatory checks:
(1)~\emph{Comment-Stripped Integrity:} strip all nested Lean block (\texttt{/- ... -/}) and line (\texttt{--}) comments before rejecting any occurrence of \texttt{sorry}, \texttt{admit}, \texttt{axiom}, or \texttt{sorryAx};
(2)~\emph{Canonical Target Identity:} locate the declared theorem matching the target \texttt{short\_\allowbreak name} and assert exact equality of its normalized type signature (stripping docstrings, attributes, visibility modifiers, and whitespace) against $h(v)$;
(3)~\emph{Canonical Scope Reconstruction:} prepend the unmodified source file prefix up to $b_{\text{start}}(v)$ so imports, namespaces, notations, and preceding lemmas match the repository's exact elaboration context; and
(4)~\emph{Real Kernel Check:} invoke the unmodified Lean~4 \texttt{v4.36.0} kernel against the pre-compiled \texttt{.olean} environment, awarding binary reward $R=1$ if and only if exit status is 0.

\section{Method}
\label{sec:method}

HyperLean puts the proof hypergraph $\mathcal{H}$ to work in two complementary regimes that share the same zero-leakage visibility rules (Section~\ref{sec:verification}):
\begin{enumerate}
    \item \textbf{Training-time graph integration} (Sections~\ref{sec:unified_cpt}--\ref{sec:grpo}) embeds autonomous graph search directly into open-weight model pretraining via 50/50 mixed plain-and-search CPT, supported by controlled dependency-cone SFT and online GRPO ablations.
    \item \textbf{Test-time subgoal-guided retrieval} (Section~\ref{sec:subgoal_retrieval}) equips frontier reasoning models with a training-free retrieval loop that probes partial proofs in Lean~4 and queries name-independent statement indices, symbol-aware local graphs, and the imported library against every live intermediate subgoal.
\end{enumerate}

\subsection{50/50 Mixed Plain-and-Search CPT and Active Lookup}
\label{sec:unified_cpt}

Because oracle dependency cones are unavailable at evaluation time, passive cone conditioning alone cannot teach a prover how to locate relevant lemmas inside a 17.24M-declaration library.
Diagnostic retrieval on 64 held-out \texttt{val} multi-hop theorems shows that naive queries containing the target theorem's own new name achieve 0.0\% (0/30) recall, whereas stripping the target's own name and issuing 1--3 single-concept full-text queries over type-signature identifiers plus 1-hop \texttt{expand\_\allowbreak cone} recovers ground-truth cone nodes on \textbf{78.1\%} (50/64) by exact $\operatorname{id}$ and \textbf{90.6\%} (58/64) by exact \texttt{short\_\allowbreak name} in 22\,ms/theorem under zero-leakage filtering (including cross-file targets with zero same-file hits).

\paragraph{Offline Trajectory Synthesis and Dynamic 50/50 Random Mixing.}
To embed autonomous hypergraph search directly into continual pretraining without database I/O contention during training or degradation of bare proving, we construct two aligned token streams over \texttt{train} and sample them dynamically at a 50/50 packed-sequence ratio into $T = 16{,}384$-token blocks (Appendix~\ref{app:repro}):
\begin{itemize}
    \item \textbf{Plain Lean~4 Stream ($p = 0.5$ of packed sequences):} 5.650B tokens across 422,761 clean \texttt{train} files (15.90M declarations in within-file topological order) with \emph{zero} extra prompt or wrapper tags, fitting $\approx 96\%$ of whole files inside 16,384 tokens.
    \item \textbf{Hypergraph-Search Trajectory Stream ($p = 0.5$ of packed sequences):} 421,429 complete, unsplit zero-leakage trajectories (0.563B tokens, mean 1,335 tokens, 57.7\% exact 1-hop ground-truth premise hit rate, cycled dynamically across the CPT schedule). Each trajectory is synthesized offline over $\mathcal{H}_{\text{train}}$ in four steps: (1)~prepend a single comment cue (\texttt{-- [Hypergraph Search Available: grep\_\allowbreak hypergraph(query), expand\_\allowbreak cone(decl\_\allowbreak id)]}) before the bare header $h(v)$; (2)~strip the target's own new name and emit \texttt{<tool\_call>} queries over 1--3 type-signature concepts; (3)~execute zero-leakage \texttt{grep\_\allowbreak hypergraph} and 1-hop \texttt{expand\_\allowbreak cone} (verifying root permissions before edge traversal) to insert realistic distractor-bearing \texttt{<tool\_response>} blocks from $\mathcal{H}_{\text{train}}$; and (4)~append the verified gold proof $y(v)$ and \texttt{<|endoftext|>}. Sequences are packed strictly on whole-trajectory boundaries so no \texttt{<tool\_call>}/\texttt{<tool\_response>} pair is ever split across blocks.
\end{itemize}

\paragraph{Shifted Masked Unified CPT Objective.}
Let a packed sequence $\mathbf{x} = (x_1, \dots, x_T)$ carry a binary supervision mask $m_t \in \{0, 1\}$.
For plain Lean~4 sequences, $m_t = 1$ for every token; for hypergraph-search sequences, $m_t = 1$ on all \texttt{<tool\_call>} tokens and final proof tokens $y(v)$, and $m_t = 0$ strictly inside every \texttt{<tool\_response>...</tool\_response>} span (ignoring retrieved environment text in cross-entropy while allowing proof gradients to flow through attention over the retrieved premises).
Across a global batch $\mathcal{B}$, we align masks to next-token targets $x_{t+1}$ and normalize by the exact global valid-token count across all distributed workers so variable tool-response lengths never distort per-step gradient scales:
\begin{equation}
\mathcal{L}_{\text{CPT}}(\theta) = -\frac{\sum_{\mathbf{x} \in \mathcal{B}} \sum_{t=1}^{T-1} m_{t+1} \log \pi_\theta(x_{t+1} \mid x_{\le t})}{\sum_{\mathbf{x} \in \mathcal{B}} \sum_{t=1}^{T-1} m_{t+1}}.
\label{eq:cpt}
\end{equation}
Because plain sequences carry zero mode cues while search sequences carry the single comment header, one checkpoint cleanly switches between bare proving and autonomous multi-turn search at test time without cross-mode interference.

\subsection{Bounded Dependency-Cone SFT (Controlled Mechanism Formulation)}
\label{sec:cone_sft}

Given a target theorem $v \in \mathcal{V}_{\text{train}}$ with sanitized header $h(v)$ and verified proof $y(v)$, we extract its bounded upstream dependency cone $\mathcal{K}(v) \subset \mathcal{V}_{\text{train}} \setminus \{v\}$ using the four-step leak-free reverse AND-BFS procedure of Section~\ref{sec:data} (Figure~\ref{fig:walkthrough}b), retaining up to 6 topologically ordered headers from foundational definitions toward immediate helpers within the prompt budget.

To isolate dependency-cone conditioning in our controlled \texttt{Qwen3-8B} study (Section~\ref{sec:controlled_ablation}), we train two matched SFT arms over identical target theorems $\{v_i\}_{i=1}^N$ and identical general-replay samples: \textbf{Flat SFT} provides only module context and $h(v_i)$, whereas \textbf{Cone SFT} prepends $\{h(u) : u \in \mathcal{K}(v_i)\}$ before $h(v_i)$.
Both arms mask all prompt tokens to $-100$ and enforce exact equality of supervised assistant tokens ($\sum_i |y(v_i)|_{\text{Flat}} = \sum_i |y(v_i)|_{\text{Cone}} = 10{,}202{,}192$).
Because Cone SFT prompts expose additional upstream signatures during the forward pass, we scope this study as a matched-output-supervision ablation and leave matched-prompt-token retrieval controls to our full-epoch post-CPT SFT stage (Section~\ref{sec:limitations}).

\subsection{Online Agentic Reinforcement Learning (50/50 GRPO)}
\label{sec:grpo}

We expose two read-only tools backed by a local index over $\mathcal{H}_{\text{train}}$:
(1)~\texttt{grep\_\allowbreak hypergraph(query, k)}, an \texttt{AND}-first BM25 full-text search with \texttt{OR} fallback over declaration names, signatures, and docstrings (87.5\,ms mean latency); and
(2)~\texttt{expand\_\allowbreak cone(decl\_\allowbreak id, k)}, 1-hop upstream premise expansion over $\mathcal{E}_{\text{train}}$ (5.4\,ms mean latency, verifying that the queried root is permitted before traversing edges).
A single HyperLean checkpoint supports three test-time inference modes:
\emph{Bare Inference} (single-turn proof from module context and $h(v)$, no tools),
\emph{Static-Cone Inference} (proof composition given pre-extracted headers $\mathcal{K}(v)$), and
\emph{Autonomous Hypergraph Inference} (up to 4 interactive turns issuing \texttt{grep\_\allowbreak hypergraph} and \texttt{expand\_\allowbreak cone} calls, followed by a complete Lean~4 proof verified by the canonical kernel gate).

\paragraph{50/50 Agentic Hypergraph-GRPO.}
To optimize both autonomous search queries and multi-hop proof generation directly against Lean~4 kernel rewards while preserving standalone proving, we carry the same 50/50 tool-versus-bare discipline into online reinforcement learning via \textbf{50/50 Agentic Hypergraph-GRPO} (Algorithm~\ref{alg:grpo} in Appendix~\ref{app:repro}).
At each optimization step $s \in \{1, \dots, S\}$, worker $k \in \{0, \dots, W-1\}$ alternates between tool-enabled multi-turn proving and bare single-turn proving via $\texttt{use\_tools}_k = ((k + s) \bmod 2 == 0)$.
For each prompt $q$ and group of $G=8$ rollouts $\{\tau_i\}_{i=1}^G$, the four-stage canonical Lean~4 kernel gate assigns binary reward $R_i \in \{0, 1\}$, yielding group advantage $\hat{A}_i = (R_i - \bar{R})/(\sigma_R + 10^{-4})$ (with mean $\bar{R}$, standard deviation $\sigma_R$, and $\hat{A}_i = 0$ on uniform groups).
Let $a_{i,t}$ and $s_{i,t}$ denote the generated token and prefix state at step $t$, let $m_{i,t} \in \{0, 1\}$ mask all prompt and \texttt{<tool\_response>} tokens (so policy gradients update only \texttt{<tool\_call>} and proof tokens), and let $\rho_{i,t} = \pi_\theta(a_{i,t} \mid s_{i,t}) / \pi_{\theta_{\text{old}}}(a_{i,t} \mid s_{i,t})$ and $\eta_{i,t} = \pi_{\text{ref}}(a_{i,t} \mid s_{i,t}) / \pi_\theta(a_{i,t} \mid s_{i,t})$ be the policy and frozen-reference ratios.
With clipping parameter $\epsilon=0.2$ and KL weight $\beta=0.02$, we minimize:
\begin{equation}
\mathcal{L}_{\text{GRPO}}(\theta) = -\frac{1}{G}\sum_{i=1}^{G} \frac{1}{\sum_t m_{i,t}} \sum_{t} m_{i,t} \Big[ \min\!\big(\rho_{i,t}\hat{A}_i,\, \operatorname{clip}(\rho_{i,t}, 1-\epsilon, 1+\epsilon)\hat{A}_i\big) - \beta\, \big(\eta_{i,t} - \log \eta_{i,t} - 1\big) \Big].
\label{eq:grpo}
\end{equation}
In this paper, our 40-step GRPO pilot (Section~\ref{sec:controlled_ablation}) validates the 50/50 tool/bare RL loop end-to-end on \texttt{Qwen3-8B}; scaling post-CPT RL over a hop-depth curriculum is left to future work (Section~\ref{sec:limitations}).

\subsection{Subgoal-Guided Statement-Canonical Retrieval (Test-Time)}
\label{sec:subgoal_retrieval}

Whereas open-weight CPT and GRPO models use the lightweight two-tool graph API above (\texttt{grep\_\allowbreak hypergraph}, \texttt{expand\_\allowbreak cone}), frontier reasoning models already possess strong Lean~4 coding fluency and can exploit richer compiler-coupled tools without finetuning.
On multi-file research formalizations, however, both static text retrieval and pure compiler trial-and-error hit four structural bottlenecks:
(1)~\emph{subgoal drift}---once a multi-step proof opens with \texttt{intro}, \texttt{cases}, or \texttt{have}, the live intermediate subgoal $g_k$ differs sharply in variables and head relation from the initial statement $g_0$;
(2)~\emph{name and syntactic mismatch}---valid lemmas often use different identifiers, word orders, variable names, coercions ($\uparrow$), or flipped relations ($\ge$ vs.\ $\le$, $a = b$ vs.\ $b = a$);
(3)~\emph{cross-file blindness}---a single-file prompt hides lemmas in explicitly imported upstream project modules as well as analogous proof idioms across the corpus; and
(4)~\emph{turn-budget starvation}---when fast lemma lookups share the same turn cap as Lean debugging, looking up premises cannibalizes error-repair rounds.
\textbf{HyperLean Subgoal Retrieval} resolves all four bottlenecks in a training-free loop over $\mathcal{H}$ under the strict zero-leakage visibility rules of Section~\ref{sec:verification} (summarized in Table~\ref{tab:retrieval_layers}).

\paragraph{Interactive Lean Subgoal Loop and Error Guard.}
Given a partial tactic prefix $\tau$ submitted inside the target's \texttt{by} block, the subgoal probe executes $\tau$ in the exact preceding Lean~4 \texttt{v4.36.0} environment:
\begin{equation}
\textsc{Probe}(g_0, \tau) \;\longmapsto\;
\begin{cases}
\big(\texttt{ERR},\; e_1,\; \mathcal{R}_{\text{err}}(e_1)\big) & \text{if compiler log has errors } e_1 \neq \emptyset, \\
\texttt{SOLVED} & \text{if } e_1 = \emptyset \text{ and unsolved goals } \mathcal{G}(\tau) = \emptyset, \\
\big(\texttt{OPEN},\; g_k,\; \mathcal{R}_{\text{lean}}(g_k) \cup \mathcal{R}_{\text{graph}}(g_k)\big) & \text{otherwise, for live subgoal } g_k \in \mathcal{G}(\tau).
\end{cases}
\label{eq:subgoal_probe}
\end{equation}
Checking the Lean compiler error log \emph{before} testing whether $\mathcal{G}(\tau)$ is empty is essential: without this guard, Lean~4's error recovery can swallow a failing tactic and report zero remaining goals, returning a false completion signal.
When $\tau$ fails, $\mathcal{R}_{\text{err}}(e_1)$ automatically attaches matching library signatures (for unknown identifiers or fields) or graph candidates (for unsolved goals).
When $\tau$ cleanly advances to an open subgoal $g_k$, the probe prints $g_k$'s exact local context, runs \texttt{intros} on universally quantified goals so Lean unification matches under bound variables, and dispatches both environment-level type unification $\mathcal{R}_{\text{lean}}(g_k)$ (testing \texttt{apply}/\texttt{iff} + \texttt{assumption} and reporting remaining subgoals) and graph/statement retrieval $\mathcal{R}_{\text{graph}}(g_k)$.

\paragraph{What the Proof Hypergraph Retrieves.}
Unlike flat text search that only returns keyword-matched lines, $\mathcal{H}$ exposes four complementary classes of mathematical evidence:
\begin{itemize}
    \item \emph{Same-file and upstream-import premises:} all visible preceding declarations in the target file plus up to 128 theorems/lemmas from modules transitively imported upstream along the acyclic \texttt{file\_\allowbreak imports} DAG (e.g., \texttt{PaperLib.*} and \texttt{TauCeti.*}, strictly blocking the target file, downstream modules, and any same-$h_{\text{type}}$ declaration). Entries are indexed with identifier stems and 28 mathematical operator tags ($\le \mapsto \texttt{le}$, $\sum \mapsto \texttt{sum}$, $\int \mapsto \texttt{integral}$, $\|\cdot\| \mapsto \texttt{norm}$, $^{-1} \mapsto \texttt{inv}$, $\in \mapsto \texttt{mem}$, $\subseteq \mapsto \texttt{subset}$, $\leftrightarrow \mapsto \texttt{iff}$, plus core two-letter stems) and ranked by local IDF with a $+0.5\times$ boost along visible outgoing hyperedges.
    \item \emph{Structural usage context:} neighboring declarations (\texttt{surrounding\_\allowbreak decls}) and downstream consumers (\texttt{find\_\allowbreak uses}) showing how a paper-local definition is actually unfolded or rewritten in existing proofs.
    \item \emph{Cross-corpus analogous theorems and proof idioms:} structurally matching declarations across the 72-build corpus paired with visibility-verified 1-line tactic sketches and optional full reference proofs (\texttt{read\_\allowbreak proof}), showing the prover \emph{how} analogous goals are closed rather than only \emph{what} is true.
    \item \emph{Environment-verified library lemmas:} live type- and name-indexed lookup across all non-compiler imported modules (\texttt{Mathlib}, \texttt{Init}, \texttt{Std}, and upstream project modules, guarded by an explicit output sentinel so trailing attributes such as \texttt{@[simp, grind =]} never truncate output).
\end{itemize}

\paragraph{How Multi-View Canonical Search Works.}
To eliminate sensitivity to naming conventions and surface syntax, HyperLean canonicalizes both declaration names and logical statements across two deterministic SQLite indices:
\begin{itemize}
    \item \textbf{Canonical Name Families and Order-Free Subwords (\texttt{lean\_\allowbreak names\_\allowbreak v1.sqlite}, 17.24M rows).}
    Every declaration short name is normalized by Unicode folding, case folding, and stripping underscores, namespaces, and trailing subscripts into a canonical family.
    When an exact family misses (for instance, swapped word order such as \texttt{sum\_\allowbreak mul\_\allowbreak le} vs.\ \texttt{mul\_\allowbreak sum\_\allowbreak le}), search falls back to order-independent bag-of-subwords Jaccard matching and, for unresolved qualified names, automatically queries the imported Lean~4 environment while always returning exact Lean identifiers.
    \item \textbf{Multi-View $\alpha$-Normalized Statement Index (\texttt{lean\_\allowbreak statements\_\allowbreak v1.sqlite}, 2,999,249 declarations $\to$ 5,669,933 canonical views).}
    Rather than hashing a theorem into one brittle string, our indexer strips the theorem name, peels leading $\forall$ quantifiers, strips coercions ($\uparrow$), and sequentially $\alpha$-renames bound variables (including primed and indexed variables such as $u'$, $x_1$, $a_0$) to positional placeholders \texttt{\$0, \$1, \dots}, then emits \emph{multiple canonical views per theorem}: the normalized goal, symmetric flips for $=, \neq, \leftrightarrow$, direction-flipped inequalities ($\ge, > \leftrightarrow \le, <$), and directional \texttt{.mp}/\texttt{.mpr} views for biconditionals.
    For example, \texttt{theorem alphaProbe (u' v' : Nat) : u' + v' = v' + u'} and \texttt{$\forall$ x1 y1 : Nat, y1 + x1 = x1 + y1} both map to the same canonical view \texttt{\$0 + \$1 = \$1 + \$0} (matching \texttt{Nat.add\_\allowbreak comm} with 0 remaining subgoals in Lean~4), while a single lemma stating $a \ge b \leftrightarrow c = d$ simultaneously indexes $b \le a$, $d = c$, and both implication directions.
    When complex nesting still breaks exact view matches, \emph{relaxed conclusion-skeleton retrieval} re-ranks visible declarations by head relation ($\le, =, \leftrightarrow, \in, \subseteq$), distinctive symbol overlap, and conclusion shape, attaching a 1-line tactic sketch.
    (Our 1,000-theorem frontier evaluation in Section~\ref{sec:frontier_subgoal} was measured on the base 2,999,249-declaration full-signature and conclusion index; the expanded 5,669,933-view table is included and verified via unit tests and live Lean~4 probes in our public release.)
\end{itemize}

\begin{table}[t]
\centering
\caption{\textbf{Design of HyperLean Subgoal Retrieval.} Each layer targets a distinct bottleneck of multi-file research theorem proving and returns complementary evidence under zero-leakage visibility.}
\label{tab:retrieval_layers}
\footnotesize
\setlength{\tabcolsep}{5pt}
\renewcommand{\arraystretch}{1.18}
\begin{tabular}{@{}>{\raggedright\arraybackslash}p{3.1cm}>{\raggedright\arraybackslash}p{4.1cm}>{\raggedright\arraybackslash}p{4.3cm}>{\raggedright\arraybackslash}p{4.0cm}@{}}
\toprule
\textbf{Bottleneck} & \textbf{HyperLean Mechanism} & \textbf{What It Retrieves} & \textbf{Concrete Example} \\
\midrule
Subgoal drift ($g_0 \to g_k$) & Live Lean~4 probe + compiler error guard + \texttt{intros} & Exact open subgoal $g_k$, errors, verified applicable lemmas & \texttt{apply}/\texttt{iff} + \texttt{assumption} $\to$ remaining goals \\
Name / word-order mismatch & Canonical name index (17.24M) + subword Jaccard & Exact Lean identifiers across casing and namespace styles & \texttt{sum\_mul\_le} $\leftrightarrow$ \texttt{mul\_sum\_le} \\
Syntax / variable mismatch & Multi-view $\alpha$-statement index (5.67M views) + skeleton & Name-/letter-invariant matches + 1-line tactic sketches & \texttt{u'+v'=v'+u'}, $\forall x_1 y_1$ $\to$ \texttt{\$0+\$1=\$1+\$0} \\
Cross-file \& proof-pattern gap & Upstream \texttt{file\_imports} DAG + hyperedge \& env search & \texttt{PaperLib}/\texttt{TauCeti} lemmas, \texttt{find\_uses}, \texttt{read\_proof} & Unfolding local defs via upstream helpers \\
Turn-budget starvation & Decoupled lookup turns (+4 read-only bonus turns) & Fast lemma queries without consuming Lean debug turns & 3.11 mean turns; $-31.1\%$ Lean probes \\
\bottomrule
\end{tabular}
\end{table}

\paragraph{Toolset and Decoupled Lookup Turns.}
The prover interacts through a compact read-only toolset---subgoal probing (\texttt{search\_\allowbreak subgoal}), local/upstream graph lookup (\texttt{find\_\allowbreak lemma}, \texttt{surrounding\_\allowbreak decls}, \texttt{find\_\allowbreak uses}, \texttt{similar\_\allowbreak theorems}), proof inspection (\texttt{read\_\allowbreak proof}), lemma trial (\texttt{try\_\allowbreak lemma}), and library lookup (\texttt{mathlib\_\allowbreak lemma})---plus at most one bounded draft check before the final turn.
Crucially, turns that issue exclusively read-only retrieval calls (without Lean execution) receive up to 4 decoupled bonus turns outside the 8-turn Lean debugging cap, preventing fast lookups from stealing compiler repair rounds on multi-step proofs.
All final scores come exclusively from the independent Lean~4 \texttt{v4.36.0} kernel verifier with zero timeout.

\section{Experiments}
\label{sec:experiments}

We evaluate HyperLean in two complementary regimes that mirror our two method tracks: we first present test-time subgoal-guided retrieval on frontier reasoning provers (Section~\ref{sec:frontier_subgoal}, matching Section~\ref{sec:subgoal_retrieval}), then evaluate training-time graph integration via open-weight CPT (Section~\ref{sec:main_results}, matching Section~\ref{sec:unified_cpt}) and controlled SFT/GRPO mechanism ablations (Sections~\ref{sec:controlled_ablation}--\ref{sec:forensic}, matching Sections~\ref{sec:cone_sft}--\ref{sec:grpo}).

\subsection{Benchmarks and Evaluation Protocol}
\label{sec:eval_protocol}

\paragraph{Primary Full-Scale Benchmark (\texttt{test\_balanced\_1000}, $n=1{,}000$).}
Our main evaluation uses \texttt{test\_balanced\_1000}, comprising 1,000 strictly held-out, kernel-pre-verified Lean~4 theorems from 63 unseen \texttt{google/formal-papers} repositories evenly stratified across all 10 named mathematical domains (96--106 items per domain), three difficulty tiers (346 easy, 356 medium, 298 hard), and 98.0\% multi-hop targets (543 at 2--3 hops, 365 at 4--8 hops, 72 at 9+ hops).
Because frontier API provers and 9B continual-pretraining checkpoints test distinct capabilities, they follow two explicitly separated input protocols on this identical theorem set (and are never compared head-to-head across protocols):
(i)~\emph{Frontier contextual proving} (\texttt{Kimi~K3.1}) supplies the full preceding file prefix per miniCTX~\cite{hu2024minictx} under uniform sampling ($T=0.6$, $\text{top\_p}=0.95$, 32,768 max tokens, high reasoning effort, up to 8 Lean debugging turns plus up to 4 decoupled read-only lookup turns for retrieval), isolating cross-file retrieval and live subgoal proving against single-turn bare proving and interactive Lean without retrieval; and
(ii)~\emph{Open-weight prefix-free proving} (\texttt{Qwen3.5-9B}, base vs.\ step~4,000 at 18.6\% of one epoch with no SFT or RL) provides only the bare target theorem header without the preceding file prefix, forcing the model to autonomously reconstruct even local-file premises via up to 4 graph-search turns (zero oracle premises) for $k \in \{1, 2, 4, 8\}$ attempts (1 greedy plus $k-1$ samples at $T=0.6$, denoted \texttt{hybrid@k}).
Every generated proof in both regimes is verified against the unmodified Lean~4 \texttt{v4.36.0} kernel (Section~\ref{sec:verification}), with paired significance assessed via exact two-sided McNemar tests.

\paragraph{Controlled Mechanism Ablation Benchmark ($n=138$).}
To isolate the causal role of bounded dependency-cone supervision and test 50/50 GRPO without confounding backbone changes, we report our controlled 24K LoRA study on \texttt{Qwen3-8B}~\cite{qwen2025qwen3} over 138 strictly non-\texttt{rfl} multi-hop theorems from 294 disjoint held-out modules (\texttt{val\_64}: 32 short 3--6 lines, 32 medium 7--18 lines; \texttt{test\_74}: 48 short, 26 medium; depths 2--10), reporting greedy \texttt{pass@1} ($T=0.0$) and 4-attempt \texttt{hybrid@4} ($T=0.0$ plus three $T=0.6$ samples).

\subsection{Frontier Reasoning Provers with Subgoal-Guided Retrieval}
\label{sec:frontier_subgoal}

\paragraph{0-LLM Statement-Probe Audit (2,000 Theorems).}
Before calling any language model, we audited the statement probe alone across all 2,000 disjoint theorems in \texttt{val\_balanced\_1000} and \texttt{test\_balanced\_1000}.
All 2,000/2,000 probes completed, surfacing at least one Lean-applicable candidate on 1,781/2,000 theorems (89.1\%; 881/1,000 val, 900/1,000 test), including 267 project-local hits and 155 exact normalized structural matches.
Without any LLM calls, a single-step \texttt{apply <;> assumption} proof passed independent Lean compilation on 74/2,000 theorems (3.7\%: 46 easy, 21 medium, 7 hard; 62 project-local and 12 library lemmas), establishing a nontrivial structural floor while confirming that multi-step proof synthesis remains essential on hard theorems.

\begin{figure*}[t]
\centering
\includegraphics[width=\textwidth]{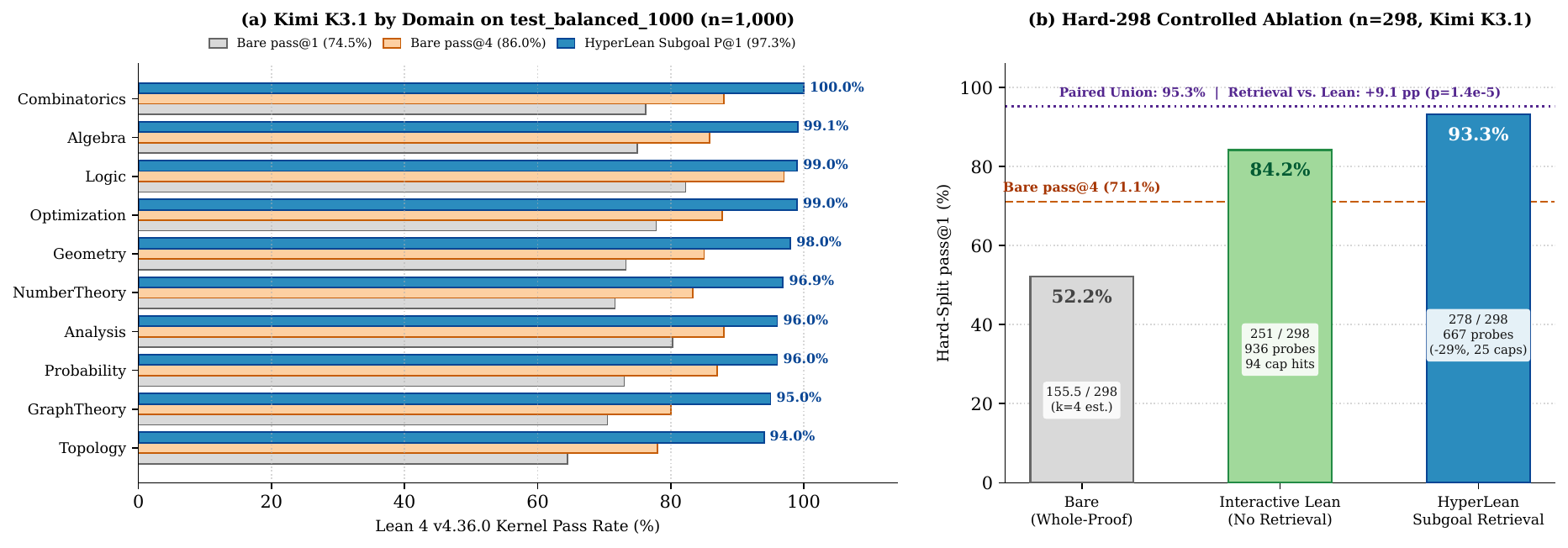}
\caption{\textbf{Frontier Reasoning Prover Results on \texttt{test\_balanced\_1000} (\texttt{Kimi~K3.1}).} (a)~Single-attempt \texttt{pass@1} with HyperLean Subgoal Retrieval beats both bare \texttt{pass@1} and bare \texttt{pass@4} across all 10 mathematical domains (\textbf{97.3\%} overall, 94.0\%--100.0\% per domain). (b)~Controlled Hard-298 ablation ($n=298$) compares Bare (52.2\%), Interactive Lean without retrieval (84.2\%, 936 probes), and HyperLean Subgoal Retrieval (\textbf{93.3\%}, +9.1\,pp, McNemar $p=1.4 \times 10^{-5}$, 667 probes [$-29\%$], 3.8$\times$ fewer cap hits, 95.3\% paired union).}
\label{fig:frontier}
\end{figure*}

\paragraph{Full 1,000-Theorem Frontier Results.}
Table~\ref{tab:frontier_test1000} and Figure~\ref{fig:frontier}a summarize frontier evaluation on \texttt{test\_\allowbreak balanced\_\allowbreak 1000}.
On \texttt{Kimi~K3.1}, \textbf{HyperLean Subgoal Retrieval} lifts overall \texttt{pass@1} from 74.45\% bare to \textbf{97.30\%} (973/1,000; +22.85\,pp vs.\ bare \texttt{pass@1} and +11.30\,pp above bare \texttt{pass@4} of 86.00\% in a single attempt), with 95.1\% (951/1,000) passing on the first submitted draft, \textbf{117/140 (83.6\%)} bare 0/4 failures rescued (14/16 Easy, 34/38 Medium, 69/86 Hard), and \textbf{0/612 (0.0\%)} bare 4/4 passes lost.
Across all 10 domains, single-attempt \texttt{pass@1} reaches 94.0\%--100.0\%, decisively beating both bare \texttt{pass@1} and bare \texttt{pass@4} in every domain (Combinatorics 100.0\%, Algebra 99.1\%, Logic 99.0\%, Optimization 99.0\%, Geometry 98.0\%, NumberTheory 96.9\%, Analysis 96.0\%, Probability 96.0\%, GraphTheory 95.0\%, Topology 94.0\%) and achieving 95.8\% (69/72) on 9+ hop theorems (100.0\% on Hard 9+ hop), with zero timeouts.
Four of the 27 remaining failures (\texttt{WRONG\_\allowbreak NAME}) reflect known upstream dataset metadata mismatches that also fail 4/4 in bare mode, leaving only 23 true misses out of 996 metadata-consistent items (\textbf{97.69\%}, including \textbf{344/344 = 100.0\%} valid Easy and 351/354 = 99.15\% valid Medium).

\begin{table}[t]
\centering
\caption{\textbf{Frontier Contextual Proving on \texttt{test\_balanced\_1000} (\texttt{Kimi~K3.1}, $n=1{,}000$, Zero-Timeout Lean~4 \texttt{v4.36.0} Verification).} HyperLean Subgoal Retrieval lifts single-attempt \texttt{pass@1} to \textbf{97.30\%}, decisively beating both 4-attempt bare proving (86.00\% \texttt{pass@4}) and Interactive Lean (93.80\%, $p = 3.63 \times 10^{-7}$) with fewer mean turns (3.11 vs.\ 3.24) and 31.1\% fewer Lean probe calls.}
\label{tab:frontier_test1000}
\small
\resizebox{\textwidth}{!}{%
\begin{tabular}{lcccccc}
\toprule
\textbf{Mode (\texttt{Kimi~K3.1})} & \textbf{Overall \texttt{pass@1}} & \textbf{Easy} ($n=346$) & \textbf{Medium} ($n=356$) & \textbf{Hard} ($n=298$) & \textbf{Mean Turns} & \textbf{Lean Probes / Caps} \\
\midrule
Bare (Whole-Proof; 86.00\% \texttt{pass@4}) & 74.45\% & 89.60\% & 78.37\% & 52.18\% & 1.00 & 0 / 0 \\
Interactive Lean (No Retrieval) & 93.80\% & 99.13\% & 96.63\% & 84.23\% & 3.24 & 2,013 / 135 \\
\textbf{HyperLean Subgoal Retrieval} & \textbf{97.30\%} & \textbf{99.42\%} & \textbf{98.60\%} & \textbf{93.29\%} & \textbf{3.11} & \textbf{1,387 / 33} \\
\bottomrule
\end{tabular}%
}
\end{table}

\paragraph{Controlled Retrieval Ablation (Interactive Lean vs.\ Subgoal Retrieval).}
To separate interactive Lean compiler feedback from retrieval under identical model, sampling, and 8-turn Lean debugging budgets, Table~\ref{tab:frontier_test1000}, Table~\ref{tab:hard298_ablation}, and Figure~\ref{fig:frontier}b compare \textbf{Interactive Lean (No Retrieval)} (identical subgoal checking and draft repair, zero retrieval tools) against \textbf{HyperLean Subgoal Retrieval} across all 1,000 theorems and in detail on the 298 Hard theorems.
Two clear conclusions emerge:
(1)~Interactive Lean feedback alone lifts \texttt{Kimi~K3.1} from 74.45\% bare to 93.80\% overall (Easy 99.13\%, Medium 96.63\%, Hard 84.23\% [251/298]), confirming that live Lean subgoal and error feedback eliminates most single-shot syntax and tactic errors.
(2)~Adding HyperLean Subgoal Retrieval delivers a decisive, statistically overwhelming improvement across the benchmark: overall \texttt{pass@1} rises by \textbf{+3.50\,pp} to \textbf{97.30\%} (\textbf{42 wins vs.\ 7 losses [6.0:1]}, exact two-sided McNemar $p = 3.63 \times 10^{-7}$, paired union \textbf{98.00\%}); Medium rises by \textbf{+1.97\,pp} to \textbf{98.60\%} (8 wins vs.\ 1 loss, $p = 0.039$); and Hard surges by \textbf{+9.06\,pp} (+27 theorems) to \textbf{93.29\%} (278/298, \textbf{33 wins vs.\ 6 losses [5.5:1]}, exact McNemar $p = 1.43 \times 10^{-5}$, paired union \textbf{95.30\%}).
Crucially, these accuracy gains arrive with \emph{lower} interaction overhead: mean turns across all 1,000 theorems drop from 3.24 to \textbf{3.11}, Lean subgoal probes fall by \textbf{31.1\%} overall (2,013 $\to$ 1,387; \textbf{28.7\%} on Hard: 936 $\to$ 667), and 5-call subgoal cap exhaustions fall by \textbf{4.1$\times$} (135 $\to$ 33; \textbf{3.8$\times$} on Hard: 94 $\to$ 25).
On Hard-298, retrieval wins \textbf{9 of 10 mathematical domains}---including \textbf{100.0\%} on Hard Algebra (32/32 vs.\ 87.5\%) and Hard Combinatorics (29/29 vs.\ 86.2\%), +15.2\,pp on Probability (87.9\% vs.\ 72.7\%), +12.1\,pp on Topology (90.9\% vs.\ 78.8\%), +11.1\,pp on Geometry (92.6\% vs.\ 81.5\%), +9.7\,pp on Optimization (96.8\% vs.\ 87.1\%), and \textbf{100.0\%} on Hard 9+ hop targets (17/17 vs.\ 94.1\%)---trailing only on Hard NumberTheory (89.7\% vs.\ 96.6\%).
Diagnostic ablations explain why upstream import visibility and decoupled lookup turns are decisive: before unlocking explicitly imported upstream project modules (\texttt{PaperLib.*}, \texttt{TauCeti.*}) and separating read-only lookups from the 8-turn Lean debugging cap, Hard \texttt{pass@1} sat at 84.56\% (near Interactive Lean's 84.23\%) because 20 of 22 retrieval losses hit turn~8 prematurely while looking up cross-module lemmas.

\begin{table}[t]
\centering
\caption{\textbf{Controlled Hard-Split Ablation on \texttt{test\_balanced\_1000} (\texttt{Kimi~K3.1}, $n=298$ Hard Theorems, Zero-Timeout \texttt{pass@1}).} Bare reports unbiased Chen \texttt{pass@1} from $k=4$ samples; interactive modes use $k=1$. Adding HyperLean Subgoal Retrieval lifts Hard \texttt{pass@1} by +9.06\,pp ($p = 1.43 \times 10^{-5}$) while cutting Lean probe calls by 28.7\% and cap hits by 3.8$\times$.}
\label{tab:hard298_ablation}
\small
\resizebox{\textwidth}{!}{%
\begin{tabular}{lccccccc}
\toprule
\textbf{Variant (\texttt{Kimi~K3.1}, Hard $n=298$)} & \textbf{Lean Check} & \textbf{Retrieval} & \textbf{Hard \texttt{pass@1}} & \textbf{Solved} & \textbf{Lean Probes / Caps} & \textbf{4--8 Hop} & \textbf{9+ Hop} \\
\midrule
Bare (Whole-Proof, single turn) & No & None & 52.18\% & 155.5 / 298 & 0 / 0 & 52.8\% & 76.5\% \\
Interactive Lean (No Retrieval) & Yes & None & 84.23\% & 251 / 298 & 936 / 94 & 85.5\% & 94.1\% \\
\textbf{HyperLean Subgoal Retrieval (Full)} & Yes & \textbf{Statement + Subgoal + Lib + Import Graph} & \textbf{93.29\%} & \textbf{278 / 298} & \textbf{667 / 25} & \textbf{93.5\%} & \textbf{100.0\%} \\
\bottomrule
\end{tabular}%
}
\end{table}

\subsection{Open-Weight Continual Pretraining on \texttt{test\_balanced\_1000} (\texttt{Qwen3.5-9B})}
\label{sec:main_results}

Table~\ref{tab:main_test1000} evaluates training-time graph integration on \texttt{test\_balanced\_1000} ($n=1{,}000$) using a single frozen checkpoint of \texttt{Qwen3.5-9B} (step~4,000, 18.6\% of one epoch, without SFT or RL).
Untrained base \texttt{Qwen3.5-9B} passes only 2/1,000 theorems (0.20\%) at \texttt{pass@1} and 12/1,000 (1.20\%) at \texttt{hybrid@8}, failing primarily from unsolved goals (385/1,000), syntax errors (130/1,000), duplicate declarations (55/1,000), and illegal \texttt{sorry}/axiom attempts (30/1,000).
On the identical step~4,000 checkpoint, mixed plain-and-search CPT delivers three clear findings:
\begin{enumerate}
    \item \textbf{Strong Standalone Bare Proving with Zero Cross-Mode Interference.} Without any hypergraph access or tool cues, greedy \texttt{pass@1} rises $33.0\times$ from 0.20\% to \textbf{6.60\%} (66/1,000) and scales smoothly to \textbf{10.80\%} at \texttt{hybrid@8} (108/1,000), with \textbf{0.0\%} hallucinated tool calls and \textbf{0} illegal \texttt{sorry}/axiom emissions.
    \item \textbf{Nearly $2\times$ Lift from Autonomous Hypergraph Search (Zero Oracle Premises).} Enabling read-only \texttt{grep\_\allowbreak hypergraph} and \texttt{expand\_\allowbreak cone} over $\mathcal{H}_{\text{train}}$ activates tool use on \textbf{100.0\%} of test theorems and nearly doubles pass rates at every sampling budget: \textbf{12.30\%} \texttt{pass@1} (+5.70\,pp, $1.86\times$, $61.5\times$ over base), \textbf{15.40\%} \texttt{hybrid@2} (+7.70\,pp, $2.00\times$), \textbf{17.50\%} \texttt{hybrid@4} (+8.70\,pp, $1.99\times$), and \textbf{20.10\%} \texttt{hybrid@8} (201/1,000, +9.30\,pp, $1.86\times$).
    \item \textbf{Decisive Paired Statistical Significance.} On the identical 1,000 theorems, autonomous search wins 73 search-only vs.\ 16 bare-only theorems at \texttt{pass@1} (exact McNemar $p = 7.24 \times 10^{-10}$) and 104 search-only vs.\ 11 bare-only theorems at \texttt{hybrid@8} (exact McNemar $p = 3.82 \times 10^{-20}$).
\end{enumerate}

\begin{table}[t]
\centering
\caption{\textbf{Open-Weight CPT Results on \texttt{test\_balanced\_1000} (\texttt{Qwen3.5-9B}, $n=1{,}000$, 10 Domains, 63 Unseen Papers).} Single frozen checkpoint (step~4,000, 18.6\% epoch, without SFT or RL) under Lean~4 \texttt{v4.36.0} with zero oracle premises.}
\label{tab:main_test1000}
\small
\resizebox{\textwidth}{!}{%
\begin{tabular}{llccccc}
\toprule
\textbf{Model / Checkpoint} & \textbf{Inference Mode} & \textbf{\texttt{pass@1}} & \textbf{\texttt{hybrid@2}} & \textbf{\texttt{hybrid@4}} & \textbf{\texttt{hybrid@8}} & \textbf{Tool Rate} \\
\midrule
Base \texttt{Qwen3.5-9B} & Bare (no graph) & 2 (0.20\%) & 2 (0.20\%) & 4 (0.40\%) & 12 (1.20\%) & 0.0\% \\
HyperLean 50/50 CPT (step~4,000) & Bare (no graph) & 66 (6.60\%) & 77 (7.70\%) & 88 (8.80\%) & 108 (10.80\%) & 0.0\% \\
HyperLean 50/50 CPT (step~4,000) & Autonomous Search & \textbf{123 (12.30\%)} & \textbf{154 (15.40\%)} & \textbf{175 (17.50\%)} & \textbf{201 (20.10\%)} & 100.0\% \\
\midrule
$\Delta$ (Search $-$ Bare, paired) & Exact McNemar & +5.70\,pp ($p=7.2\times 10^{-10}$) & +7.70\,pp ($2.00\times$) & +8.70\,pp ($1.99\times$) & +9.30\,pp ($p=3.8\times 10^{-20}$) & \emptycell \\
\bottomrule
\end{tabular}%
}
\end{table}

Table~\ref{tab:breakdown_test1000} compares step~4,000 bare proving against autonomous hypergraph search across all 10 mathematical domains, dependency hop buckets, and difficulty tiers.
Autonomous search outperforms bare proving on \textbf{all 10 of 10 domains} at \texttt{hybrid@8}, with the largest relative gains on \texttt{Probability} (5.00\% $\to$ 16.00\%, $3.20\times$), \texttt{Geometry} (7.00\% $\to$ 20.00\%, $2.86\times$), \texttt{NumberTheory} (6.25\% $\to$ 14.58\%, $2.33\times$), and \texttt{Optimization} (12.24\% $\to$ 26.53\%, $2.17\times$), while reaching 30.00\% on \texttt{Combinatorics}.
Across dependency depth, autonomous search doubles bare performance on deep multi-hop proofs: 2--3 hop theorems rise from 14.55\% to \textbf{26.34\%} (143/543), 4--8 hop theorems double from 6.85\% to \textbf{13.70\%} (50/365, $2.00\times$), and 9+ hop theorems triple from 1.39\% to \textbf{4.17\%} (3/72).
Across difficulty tiers, \texttt{hybrid@8} leads on all three tiers: easy (15.61\% $\to$ \textbf{33.82\%}, $2.17\times$), medium (11.80\% $\to$ \textbf{19.38\%}, $1.64\times$), and hard (4.03\% $\to$ \textbf{5.03\%}).
Appendix Table~\ref{tab:s2_error_modes} reports the full kernel failure-mode breakdown: at step~4,000, autonomous search cuts \texttt{TIMEOUT} (220 $\to$ 148, $-72$) and \texttt{TYPE\_MISMATCH} (74 $\to$ 57, $-17$) relative to bare proving while eliminating all \texttt{sorry}/axiom and duplicate-declaration errors.

\begin{table}[t]
\centering
\caption{\textbf{Domain, Hop-Depth, and Difficulty Breakdown on \texttt{test\_balanced\_1000} (\texttt{Qwen3.5-9B}, \texttt{hybrid@8}).} Step~4,000 autonomous search outperforms base and bare proving across all 10 domains, every hop bucket, and every difficulty tier.}
\label{tab:breakdown_test1000}
\small
\resizebox{\textwidth}{!}{%
\begin{tabular}{lrrrr|lrrrr}
\toprule
\textbf{Mathematical Domain} & \textbf{$n$} & \textbf{Base} & \textbf{CPT Bare} & \textbf{CPT Search} & \textbf{Hop / Difficulty} & \textbf{$n$} & \textbf{Base} & \textbf{CPT Bare} & \textbf{CPT Search} \\
\midrule
Combinatorics & 100 & 4.00\% & 16.00\% & \textbf{30.00\%} & \texttt{0\_hop} & 2 & 0.00\% & 0.00\% & \textbf{50.00\%} \\
Optimization & 98 & 2.04\% & 12.24\% & \textbf{26.53\%} & \texttt{1\_hop} & 18 & 5.56\% & 16.67\% & \textbf{22.22\%} \\
Logic & 100 & 0.00\% & 16.00\% & \textbf{22.00\%} & \texttt{2\_3\_hop} & 543 & 1.29\% & 14.55\% & \textbf{26.34\%} \\
GraphTheory & 100 & 1.00\% & 11.00\% & \textbf{20.00\%} & \texttt{4\_8\_hop} & 365 & 1.10\% & 6.85\% & \textbf{13.70\%} \\
Geometry & 100 & 1.00\% & 7.00\% & \textbf{20.00\%} & \texttt{9p\_hop} (9+ hops) & 72 & 0.00\% & 1.39\% & \textbf{4.17\%} \\
\cmidrule(lr){6-10}
Algebra & 106 & 0.94\% & 13.21\% & \textbf{17.92\%} & \textbf{Easy} & 346 & 1.45\% & 15.61\% & \textbf{33.82\%} \\
Analysis & 100 & 1.00\% & 11.00\% & \textbf{18.00\%} & \textbf{Medium} & 356 & 1.40\% & 11.80\% & \textbf{19.38\%} \\
Probability & 100 & 0.00\% & 5.00\% & \textbf{16.00\%} & \textbf{Hard} & 298 & 0.67\% & 4.03\% & \textbf{5.03\%} \\
Topology & 100 & 1.00\% & 10.00\% & \textbf{16.00\%} & \multicolumn{5}{c}{} \\
NumberTheory & 96 & 1.04\% & 6.25\% & \textbf{14.58\%} & \textbf{Total} & \textbf{1,000} & \textbf{1.20\%} & \textbf{10.80\%} & \textbf{20.10\%} \\
\bottomrule
\end{tabular}%
}
\end{table}

\subsection{Controlled Mechanism Ablations: Dependency-Cone SFT and 50/50 GRPO (\texttt{Qwen3-8B}, $n=138$)}
\label{sec:controlled_ablation}

\begin{figure}[t]
\centering
\includegraphics[width=\linewidth]{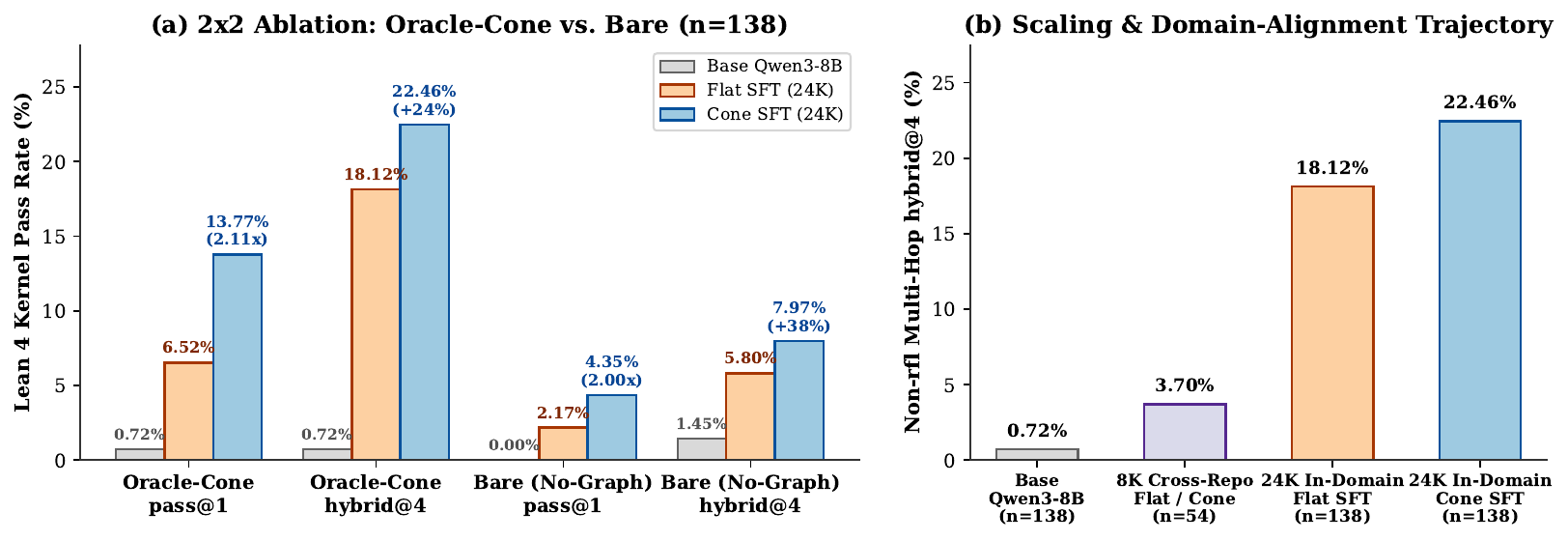}
\caption{\textbf{Controlled \texttt{Qwen3-8B} Mechanism Ablation ($n=138$).} (a)~Cone SFT outperforms token-matched Flat SFT across all four Oracle-Cone and Bare cells. (b)~Diagnostic progression from an 8K cross-repository floor ($n=54$) to 24K in-domain multi-hop SFT ($n=138$).}
\label{fig:results}
\end{figure}

To test whether explicit dependency-cone supervision improves multi-hop composition without harming standalone proving, we conduct a controlled 24K SFT study on \texttt{Qwen3-8B} with strictly matched supervised assistant tokens (10.20M tokens across both arms, zero sequence truncation).
Table~\ref{tab:bare_ablation} and Figure~\ref{fig:results}a report the full $2\times 2$ (Oracle-Cone vs.\ Bare) matrix alongside our 40-step 50/50 HyperLean-GRPO pilot.
Under identical clean Oracle-Cone upstream premises at test time, Cone SFT more than doubles Flat SFT's greedy \texttt{pass@1} overall (13.77\% vs.\ 6.52\%, +7.25\,pp, $2.11\times$; 14.06\% vs.\ 6.25\% on \texttt{val\_64} and 13.51\% vs.\ 6.76\% on \texttt{test\_74}) and lifts \texttt{hybrid@4} by +4.34\,pp (22.46\% vs.\ 18.12\%).
When all upstream premises are stripped at test time (Bare mode), Cone SFT shows no observed degradation relative to Flat SFT, achieving 6/138 vs.\ 3/138 on bare \texttt{pass@1} and 11/138 vs.\ 8/138 on bare \texttt{hybrid@4} (while absolute bare counts are small, both metrics trend positively rather than exhibiting context-dependence collapse).
Supplying upstream premises at test time lifts both Flat SFT (+12.32\,pp on \texttt{hybrid@4}) and Cone SFT (+14.49\,pp), showing that train-time cone conditioning and test-time premise access are additive.

\begin{table}[t]
\centering
\caption{\textbf{Controlled \texttt{Qwen3-8B} $2\times 2$ Ablation, 40-Step GRPO Pilot, and \texttt{Qwen3.5-9B} Cross-Check ($n=138$: \texttt{val\_64} + \texttt{test\_74}).} Bold marks the best result within each backbone block.}
\label{tab:bare_ablation}
\small
\resizebox{\textwidth}{!}{%
\begin{tabular}{lcccc|cc}
\toprule
\textbf{Model} & \textbf{Oracle-Cone \texttt{pass@1}} & \textbf{Oracle-Cone \texttt{hybrid@4}} & \textbf{Bare \texttt{pass@1}} & \textbf{Bare \texttt{hybrid@4}} & \textbf{Agentic Tool \texttt{pass@1}} & \textbf{Agentic Tool \texttt{hybrid@4}} \\
\midrule
Base \texttt{Qwen3-8B} & 1 / 138 (0.72\%) & 1 / 138 (0.72\%) & 0 / 138 (0.00\%) & 2 / 138 (1.45\%) & \emptycell & \emptycell \\
Flat SFT (24K, \texttt{Qwen3-8B}) & 9 / 138 (6.52\%) & 25 / 138 (18.12\%) & 3 / 138 (2.17\%) & 8 / 138 (5.80\%) & \emptycell & \emptycell \\
Cone SFT (24K, \texttt{Qwen3-8B}) & \textbf{19 / 138 (13.77\%)} & \textbf{31 / 138 (22.46\%)} & 6 / 138 (4.35\%) & \textbf{11 / 138 (7.97\%)} & \emptycell & \emptycell \\
HyperLean-GRPO (40 steps, \texttt{Qwen3-8B}) & 18 / 138 (13.04\%) & \textbf{31 / 138 (22.46\%)} & \textbf{7 / 138 (5.07\%)} & \textbf{11 / 138 (7.97\%)} & \textbf{4 / 138 (2.90\%)} & \textbf{9 / 138 (6.52\%)} \\
\midrule
Base \texttt{Qwen3.5-9B} & \emptycell & \emptycell & 1 / 138 (0.72\%) & 1 / 138 (0.72\%) & \emptycell & \emptycell \\
HyperLean 50/50 CPT (\texttt{Qwen3.5-9B}, early) & \emptycell & \emptycell & \textbf{8 / 138 (5.80\%)} & \textbf{14 / 138 (10.14\%)} & \textbf{21 / 138 (15.22\%)} & \textbf{27 / 138 (19.57\%)} \\
\bottomrule
\end{tabular}%
}
\end{table}

Table~\ref{tab:multihop_breakdown} stratifies \texttt{Qwen3-8B} Oracle-Cone \texttt{hybrid@4} by dependency depth $d(v)$ and proof length.
While Flat SFT and Cone SFT are close at depth~2 (26.83\% vs.\ 29.27\%, +2.44\,pp), Cone SFT opens a +9.52\,pp lead at depth~3 (19.05\% $\to$ 28.57\%) and a +10.00\,pp lead at depth~4 (25.00\% $\to$ 35.00\%), while leading on both short (3--6 line) and medium (7--18 line) proofs.
On deep 5--10 hop theorems ($n=35$), both 24K SFT models remain near zero (1/35 vs.\ 0/35), motivating full-corpus CPT and multi-turn autonomous search.

\begin{table}[t]
\centering
\caption{\textbf{Depth and Proof-Length Breakdown for Controlled \texttt{Qwen3-8B} SFT (Oracle-Cone \texttt{hybrid@4}, $n=138$).} Cone SFT gains concentrate at 3--4 hops, while 5--10 hop theorems remain open.}
\label{tab:multihop_breakdown}
\small
\resizebox{\textwidth}{!}{%
\begin{tabular}{lcccc|cc}
\toprule
\textbf{Model} & \textbf{Depth 2} ($n=41$) & \textbf{Depth 3} ($n=42$) & \textbf{Depth 4} ($n=20$) & \textbf{Depth 5--10} ($n=35$) & \textbf{Short 3--6L} ($n=80$) & \textbf{Medium 7--18L} ($n=58$) \\
\midrule
Flat SFT (24K) & 11 (26.83\%) & 8 (19.05\%) & 5 (25.00\%) & \textbf{1 (2.86\%)} & 17 (21.25\%) & 8 (13.79\%) \\
Cone SFT (24K) & \textbf{12 (29.27\%)} & \textbf{12 (28.57\%)} & \textbf{7 (35.00\%)} & 0 (0.00\%) & \textbf{21 (26.25\%)} & \textbf{10 (17.24\%)} \\
\midrule
$\Delta$ (Cone $-$ Flat) & +2.44\,pp & +9.52\,pp & +10.00\,pp & $-$2.86\,pp & +5.00\,pp & +3.45\,pp \\
\bottomrule
\end{tabular}%
}
\end{table}

\paragraph{40-Step 50/50 HyperLean-GRPO Pilot.}
Initialized from \texttt{Qwen3-8B} Cone SFT and trained for 40 steps (2,560 kernel-verified rollouts) over 416 \texttt{train}-only multi-hop problems across 11 domains, HyperLean-GRPO preserves Oracle-Cone \texttt{hybrid@4} (31/138, 22.46\%) and Bare \texttt{hybrid@4} (11/138, 7.97\%) while lifting \texttt{Qwen3-8B} Bare \texttt{pass@1} to 7/138 (5.07\%).
Without oracle premises, the GRPO policy invokes \texttt{grep\_\allowbreak hypergraph} and \texttt{expand\_\allowbreak cone} on 64.5\% of held-out problems (4/138 \texttt{pass@1}, 9/138 \texttt{hybrid@4}).
Because 27 of the 40 steps yielded uniform zero-reward rollout groups (zero reward advantage $\hat{A}_i = 0$, leaving only 13 steps with non-zero reward-advantage signal), this short 40-step run serves as an end-to-end verification of the leak-free tool loop rather than a converged RL policy, directly motivating our shift to embedding autonomous search into Unified CPT (Section~\ref{sec:unified_cpt}).

\subsection{Forensic Anti-Leakage Audit and Diagnostic Failure Modes}
\label{sec:forensic}

To verify that Cone SFT's advantage reflects genuine premise composition rather than answer leakage, we audited 9 Cone-only greedy \texttt{pass@1} wins drawn from \texttt{val\_64} and \texttt{test\_74}.
Zero of the 9 cases exhibited target leakage in the prompt premises (0/9).
In 8 of the 9 cases, Cone SFT explicitly invoked upstream cone lemmas while Flat SFT failed with \texttt{UNSOLVED\_GOALS} or \texttt{TACTIC\_FAIL}:
on depth-4 \texttt{sum\_\allowbreak blockProjMat\_\allowbreak eq\_\allowbreak one}, Cone SFT applies \texttt{ext p q; simp only [Matrix.\allowbreak one\_\allowbreak apply, Matrix.\allowbreak sum\_\allowbreak apply, blockProjMat\_\allowbreak apply]} before splitting on $p = q$;
on depth-3 \texttt{sunAntisymConst\_\allowbreak swap\_\allowbreak right}, it chains \texttt{rw [sunAntisymConst\_\allowbreak cycle, sunAntisymConst\_\allowbreak swap\_\allowbreak left]}; and
on \texttt{exists\_\allowbreak mem\_\allowbreak and\_\allowbreak eq\_\allowbreak of\_\allowbreak brouwerDegree\_\allowbreak ne\_\allowbreak zero}, it destructures \texttt{mem\_\allowbreak image\_\allowbreak of\_\allowbreak brouwerDegree\_\allowbreak ne\_\allowbreak zero} directly into the witness.

Earlier diagnostic iterations also explain why naive hypergraph SFT studies often report null or inverted results:
(1)~\emph{Shallow-Depth \texttt{rfl} Trap:} on an initial 128-task benchmark where 85.9\% of tasks had $d(v)=1$, 8K-trained Flat and Cone models tied near 18\% \texttt{pass@1} (12/64 vs.\ 11/64) because 11 of 12 passing proofs were one-line \texttt{:= by rfl} proofs.
(2)~\emph{Small Cross-Repository Floor:} evaluating those 8K cross-repository checkpoints on 54 held-out non-\texttt{rfl} multi-hop theorems yielded floor performance across all models (0/54 base, 2/54 Flat, 2/54 Cone, 3.70\% \texttt{hybrid@4}), whereas training on 24K in-domain multi-hop data escaped the floor on $n=138$ (Figure~\ref{fig:results}b; note that this diagnostic progression changes both training distribution and evaluation set).
(3)~\emph{Premise-Format and Span Sensitivity:} malformed evaluation premise prefixes caused Cone SFT to drop declaration keywords on 21.9\% of attempts before sanitization, while trailing \texttt{@[simp]} spillover caused 56/512 parse errors; fixing both reduced parse errors to 1/64 on \texttt{val\_64}.

\paragraph{Frontier Retrieval Diagnostics.}
Comparing our final retrieval configuration (97.30\%, Hard 93.29\%) against the earlier 8-turn shared-budget configuration (94.60\%, Hard 84.56\%) isolates why unlocking upstream \texttt{file\_\allowbreak imports} modules and decoupling read-only lookup turns mattered so strongly: of the 36 theorems that flipped from fail to pass (32 on Hard), 34 had previously terminated at turn~8 (30/32 on Hard), and 31 used decoupled lookup turns (13 completing in 9--12 total turns), while Hard \texttt{find\_\allowbreak lemma} blind queries fell by 38\% (526 $\to$ 328) and rich subgoal probes returning $>4$ candidates more than doubled (57 $\to$ 131).
Across the 27 remaining misses on \texttt{test\_\allowbreak balanced\_\allowbreak 1000}, 4 are known upstream \texttt{WRONG\_\allowbreak NAME} metadata mismatches and 23 are true proof failures (9 \texttt{OTHER\_ERR}, 6 \texttt{UNSOLVED\_GOALS}, 4 \texttt{TACTIC\_FAIL}, 4 \texttt{TYPE\_MISMATCH}; zero timeouts).

\section{Limitations and Future Work}
\label{sec:limitations}

Our full-scale \texttt{Qwen3.5-9B} 50/50 Mixed Plain-and-Search CPT results on \texttt{test\_balanced\_1000} currently reflect an early checkpoint at 18.6\% of one epoch (step~4,000, without SFT or RL), and our controlled \texttt{Qwen3-8B} SFT/GRPO ablations cover 24,000 theorems (0.47\% of the 5.15M multi-hop index).
On the frontier-prover side, while HyperLean Subgoal Retrieval decisively outperforms Interactive Lean without retrieval (+3.50\,pp overall to 97.30\%, +9.06\,pp on Hard to 93.29\%, $p = 3.63 \times 10^{-7}$), 23 metadata-consistent theorems still fail (mostly deep multi-step proofs requiring long algebraic or analytic derivations), and separating library-only from hypergraph-enhanced retrieval on additional frontier families alongside a plain-CPT-only baseline and matched-prompt-token SFT controls remains important future work.
Four concrete directions build directly on this release:
(1)~completing the full 5.65B-token 16,384-context 50/50 CPT epoch and distilling high-scoring 97.3\%-accuracy subgoal trajectories into post-CPT SFT and staged Cascade RL;
(2)~indexing \texttt{Mathlib~4} directly into $\mathcal{H}$ (converting 129M external symbol references into internal edges) and upgrading textual multi-view normalization toward full Lean~4 kernel \texttt{Expr} DAG indexing;
(3)~pairing subgoal-driven proving with large-scale computational counterexample search over \texttt{Formal Conjectures} (Erd\H{o}s and OEIS open problems); and
(4)~evaluating zero-shot transfer on miniF2F~\cite{zheng2022minif2f} and PutnamBench~\cite{tsoukalas2024putnambench}.

\section{Conclusion}
\label{sec:conclusion}

We introduced \textbf{HyperLean}, a unified 72-build, 17.24M-declaration Lean~4 proof-dependency hypergraph with paper-disjoint splits, transitive proof-status auditing, and 1,000-theorem 10-domain benchmarks.
Across both training-time search integration on open-weight models (\texttt{Qwen3.5-9B}: 10.8\% $\to$ 20.1\% at 8 attempts) and test-time subgoal-guided retrieval on frontier provers (\texttt{Kimi~K3.1}: 74.5\% bare / 93.8\% Interactive Lean $\to$ \textbf{97.3\%} overall \texttt{pass@1}, 52.2\% / 84.2\% $\to$ \textbf{93.3\%} Hard \texttt{pass@1}, $p = 3.6 \times 10^{-7}$), our results show that coupling live proof states with structured graph, multi-view statement, and upstream-import library retrieval substantially advances research-level formal theorem proving.

\bibliographystyle{\BibStyle}
\bibliography{references}

\clearpage
\appendix
\setcounter{table}{0}
\renewcommand{\thetable}{S\arabic{table}}
\setcounter{figure}{0}
\renewcommand{\thefigure}{S\arabic{figure}}

\section{Reproducibility, Algorithm, and Corpus Taxonomy}
\label{app:repro}

\paragraph{50/50 Mixed Plain-and-Search CPT (\texttt{Qwen3.5-9B}).}
We fine-tune \texttt{Qwen3.5-9B} (\texttt{Qwen3\_\allowbreak 5ForCausalLM}, text-only language model weights) with LoRA ($r_{\text{LoRA}}=128$, $\alpha=256$ across 248 linear modules spanning Gated DeltaNet, full attention, and MLP projections), sequence length $T = 16{,}384$, global batch size 262,144 tokens per step (16 packed sequences), fused AdamW ($\text{lr}=2\times 10^{-5}$, cosine decay), BF16 with TF32, and gradient checkpointing.
The plain stream (5.650B tokens, explicit \texttt{<|endoftext|>} separator) and the static zero-leakage hypergraph-search trajectory stream (421,429 complete trajectories, 0.563B tokens, stored as aligned memory-mapped token, mask, and offset arrays) are mixed at an exact 50/50 packed-sequence ratio with complete unsplit trajectories and global distributed valid-token normalization (Eq.~\eqref{eq:cpt}).
Inference merges the 248 LoRA modules into the base weights and evaluates using official \texttt{vLLM 0.34.0} with prefix caching (\texttt{max\_model\_len}=8,192, \texttt{max\_num\_seqs}=256, up to 4 interactive tool turns over thread-local SQLite indices) followed by 64-core parallel Lean~4 \texttt{v4.36.0} kernel verification in shared memory.

\paragraph{Controlled SFT and GRPO Hyperparameters (\texttt{Qwen3-8B}).}
Both Flat SFT and Cone SFT fine-tune \texttt{Qwen3-8B}~\cite{qwen2025qwen3} using LoRA ($r_{\text{LoRA}}=64$, $\alpha=128$, dropout $0.05$ on \texttt{q/\allowbreak k/\allowbreak v/\allowbreak o/\allowbreak gate/\allowbreak up/\allowbreak down\_\allowbreak proj}), AdamW ($\text{lr}=2\times 10^{-5}$, cosine decay, 5\% warmup), sequence length 4,096, effective batch size 64, and 2 epochs (834 steps) over 26,666 matched samples (24,000 multi-hop theorems plus 2,666 clean replay samples, exact 10,202,192 supervised tokens).
HyperLean-GRPO initializes from the merged Cone SFT checkpoint with a fresh LoRA ($r_{\text{LoRA}}=32$, $\alpha=64$, dropout $0.0$, using \texttt{disable\_adapter()} for exact $\pi_{\text{ref}}$), runs a 1-epoch 300-example 50/50 tool-format warmup ($\text{lr}=10^{-5}$), and optimizes Eq.~\eqref{eq:grpo} for $S=40$ steps ($G=8$ rollouts/prompt, 64 rollouts/step, $\text{lr}=5\times 10^{-6}$, $\beta=0.02$, $\epsilon=0.2$, $T=0.8$, max input 2,048 tokens, max output 1,024 tokens, chunked log-softmax over 256-token blocks; Algorithm~\ref{alg:grpo}).

\begin{algorithm}[t]
\caption{HyperLean 50/50 Agentic Hypergraph-GRPO}
\label{alg:grpo}
\begin{algorithmic}[1]
\REQUIRE Frozen reference $\pi_{\text{ref}}$, trainable LoRA policy $\pi_\theta$, verified \texttt{train}-only pool $\mathcal{D}_{\text{RL}}$, leak-free tool server $\mathcal{T}$, Lean~4 kernel verifier $\mathcal{V}_{\text{Lean}}$, total steps $S$, worker count $W$
\STATE Warm up $\pi_\theta$ for 1 epoch on 300 50/50 tool/bare format examples (balanced across workers)
\FOR{step $s = 1, \dots, S$}
    \STATE Assign 1 prompt $q_k \in \mathcal{D}_{\text{RL}}$ per worker $k \in \{0, \dots, W-1\}$; set $\texttt{use\_tools}_k \leftarrow ((k + s) \bmod 2 == 0)$
    \STATE Sample $G=8$ trajectories $\{\tau_{k,i}\}_{i=1}^{G}$ (up to 2 tool turns via $\mathcal{T}$ if $\texttt{use\_tools}_k$, else 1 bare turn)
    \STATE Compute binary Lean~4 rewards $R_{k,i} = \mathcal{V}_{\text{Lean}}(q_k, \tau_{k,i}) \in \{0, 1\}$ in parallel
    \STATE Compute group advantages $\hat{A}_{k,i}$ and action masks $m_{k,i,t}$ (excluding prompt and \texttt{<tool\_response>})
    \STATE Compute chunked token log-probabilities for $\pi_{\theta_{\text{old}}}$ and frozen $\pi_{\text{ref}}$
    \STATE Update $\theta$ by minimizing Eq.~\eqref{eq:grpo} with synchronized gradient accumulation
\ENDFOR
\end{algorithmic}
\end{algorithm}

\paragraph{Open-Source Artifacts and Five-Way Proof-Status Taxonomy.}
All provenance manifests (72 builds with exact commit SHAs), index-only partitions, balanced 1,000-item benchmarks, dual hypergraphs ($\mathcal{H}_{\text{train}}$: 32.07M edges; $\mathcal{H}_{\text{full}}$: 35.03M edges), and dynamic loaders are hosted at \url{https://github.com/synsis/CanonLeanBridge}.
Table~\ref{tab:s1_taxonomy} reconciles all 17,243,506 declarations across the five proof-status tags plus the 63 filtered conjecture/linter records.

\begin{table}[t]
\centering
\caption{\textbf{Five-Way Proof-Status Taxonomy Across All 72 Builds (17,243,506 Declarations).} Unfinished declarations are strictly excluded from \texttt{val} and \texttt{test}; open conjectures are live-audited against \texttt{teorth/erdosproblems}.}
\label{tab:s1_taxonomy}
\small
\resizebox{\textwidth}{!}{%
\begin{tabular}{lrl}
\toprule
\textbf{Proof-Status Tag} & \textbf{Declarations} & \textbf{Split Policy and Key Details} \\
\midrule
\texttt{verified\_proof} & 21,807 & Kernel-checked, zero \texttt{sorry}, zero nonstandard axioms \\
\texttt{clean\_source\_proof} & 17,208,736 & Zero \texttt{sorry}/axiom/upstream taint (13.35M theorems + 3.86M defs) \\
\texttt{math\_solved\_unformalized} & 2,060 & Proved in literature (\texttt{research solved}), Lean proof still \texttt{sorry} \\
\texttt{open\_conjecture\_unsolved} & 1,844 & Live-audited open conjectures \\
\texttt{partial\_sorry\_or\_axiom} & 8,996 & \texttt{train}-only (483 quarantined from \texttt{val}/\texttt{test}); 792 transitively tainted \\
\emph{Filtered stale-open / linter records} & 63 & 58 Erd\H{o}s problems already resolved in live database + 5 linter test fixtures \\
\midrule
\textbf{Total (72 builds)} & \textbf{17,243,506} & Dual graphs: $\mathcal{H}_{\text{train}}$ 32.07M edges; $\mathcal{H}_{\text{full}}$ 35.03M edges \\
\bottomrule
\end{tabular}%
}
\end{table}

\begin{table}[t]
\centering
\caption{\textbf{Lean~4 Kernel Failure-Mode Breakdown on \texttt{test\_balanced\_1000} ($n=1{,}000$, Greedy \texttt{pass@1}).} Relative to bare CPT, autonomous search sharply cuts kernel timeouts ($220 \to 148$) and type mismatches ($74 \to 57$) while eliminating all \texttt{sorry}/duplicate errors.}
\label{tab:s2_error_modes}
\small
\resizebox{\textwidth}{!}{%
\begin{tabular}{lrrrrrrrrr}
\toprule
\textbf{Model / Mode} & \textbf{PASS} & \textbf{Unsolved} & \textbf{Tactic} & \textbf{Timeout} & \textbf{Syntax} & \textbf{Type} & \textbf{Sorry/Dup} & \textbf{Name} & \textbf{Other} \\
\midrule
Base \texttt{Qwen3.5-9B} (Bare) & 2 & 385 & 65 & 132 & 130 & 12 & 85 & 4 & 185 \\
HyperLean CPT step~4,000 (Bare) & 66 & \textbf{320} & \textbf{131} & 220 & 56 & 74 & \textbf{0} & 4 & \textbf{129} \\
HyperLean CPT step~4,000 (Search) & \textbf{123} & 353 & 132 & \textbf{148} & \textbf{53} & \textbf{57} & \textbf{0} & 4 & 130 \\
\bottomrule
\end{tabular}%
}
\end{table}

\end{document}